\documentclass{article} 
\usepackage{iclr2027_conference,times}

\iclrfinalcopy

\usepackage{amsmath,amsfonts,bm}

\def\eqref#1{equation~\ref{#1}}

\def\1{\bm{1}}

\DeclareMathAlphabet{\mathsfit}{\encodingdefault}{\sfdefault}{m}{sl}
\SetMathAlphabet{\mathsfit}{bold}{\encodingdefault}{\sfdefault}{bx}{n}

\usepackage{hyperref}
\usepackage{url}
\usepackage{graphicx}
\usepackage{subfig}
\usepackage{multirow}
\usepackage{xcolor}
\usepackage{colortbl}
\usepackage[table]{xcolor}
\usepackage{booktabs}
\usepackage{enumitem}
\usepackage{makecell}
\usepackage{amssymb}
\usepackage{wrapfig}
\usepackage{algorithm}
\usepackage{algpseudocode}

\ExplSyntaxOn
\NewDocumentCommand{\bluerow}{m}
  {
    \tl_set:Nn \l_tmpa_tl {#1}
    \tl_replace_all:Nnn \l_tmpa_tl { & } { & \color{blue} }
    \color{blue}\tl_use:N \l_tmpa_tl
  }
\ExplSyntaxOff

\definecolor{tablecolor}{HTML}{AABCDB}
\definecolor{ablationcolor}{HTML}{DACFE5}
\definecolor{mathcolor}{HTML}{FFF2DF}
\definecolor{codecolor}{HTML}{EAEBD7}
\definecolor{qacolor}{HTML}{F8D5D5}
\definecolor{trustcolor}{HTML}{B5C9DF}
\definecolor{robustcolor}{HTML}{D2C4B2}
\definecolor{auditorpromptcolor}{HTML}{E3B87F}
\definecolor{softpromptcolor}{HTML}{EDB8B0}
\definecolor{IMISpromptcolor}{HTML}{B2D3A4}

\definecolor{myblue}{cmyk}{1,0.58,0,0.21}
\hypersetup{colorlinks=true,linkcolor=red,citecolor=myblue,urlcolor=red}

\title{Choose Your Moment: Selective Evolution of LLM Agents via Latent Reasoning Dynamics}

\author{Wenhao Yuan\textsuperscript{\rm 1}, Chenchen Lin\textsuperscript{\rm 1}, Jian Chen\textsuperscript{\rm 1}, Jinfeng Xu\textsuperscript{\rm 2}, Shujie Li\textsuperscript{\rm 1}, Edith Cheuk-Han Ngai$^{1,}$\thanks{Corresponding Author} \\
\textsuperscript{\rm 1} Department of Electrical and Computer Engineering, The University of Hong Kong \\
\textsuperscript{\rm 2} Department of Electrical and Computer Engineering, The University of British Columbia \\
\texttt{\{wenhao.yuan, chenchen.lin, ccccccj03, shujie.li\}@connect.hku.hk}, \\
\texttt{jinfeng.xu@ubc.ca, chngai@eee.hku.hk} \\
}

\begin{document}

\maketitle

\begin{abstract}
Long-horizon LLM agents can continually improve by consolidating accumulated experience into their model parameters, yet indiscriminate updating is neither necessary nor always beneficial. Frequent updates incur substantial training costs and may overfit transient experience or interfere with previously acquired capabilities, whereas delayed updates can force agents to repeatedly reconstruct reasoning patterns that could have been internalized. This raises a key question for self-evolving agents: \textit{when is model evolution actually worthwhile?} In this paper, we study this problem through the lens of latent reasoning dynamics and introduce \textsc{Latch}, a selective evolution framework that encodes \underline{lat}ent reasoning traje\underline{c}tories and extracts deep-to-s\underline{h}allow reasoning corrections. We further characterize whether these corrections are locally realizable by a shared parameter change and remain consistent across past queries, providing evidence of whether the accumulated reasoning patterns can be jointly internalized. These signals are then used to predict the finite-horizon advantage of updating immediately over waiting, supervised by paired update--wait rollouts that measure downstream task performance and capability retention. For evolution steps predicted to be worthwhile, we perform on-policy self-distillation, using a frozen deeper reasoning path to supervise the current shallow model on student-generated prefixes while using experience replay to mitigate degradation of prior capabilities. Experiments across long-horizon benchmarks demonstrate consistent improvements in cumulative task utility and capability retention with reduced update overhead.
\end{abstract}

\section{Introduction} \label{sec:introduction}
Large language models (LLMs) are increasingly deployed as agents that operate over extended interactions, creating opportunities to learn from experience accumulated~\citep{zhang2026coevoskills,shao2026your,yuan2026leaving}. Consolidating this experience into the model can endow agents with capabilities that persist across subsequent tasks~\citep{cao2026remember,zheng2026lifelong}. However, newly acquired experience does not necessarily justify an immediate update. A limited set of recent interactions may provide an incomplete basis for learning, while adapting to such limited evidence can compromise capabilities that remain useful elsewhere~\citep{yu2026self,qiu2025arma}. Delaying an update allows additional evidence to accumulate, but may also postpone improvements that could benefit intervening tasks. This creates a fundamental tension between responsiveness and stability in long-horizon model evolution. For a continually operating agent, the central challenge is therefore to determine when accumulated experience is sufficiently valuable to justify evolution.

In self-evolving LLM agents, model updates are typically scheduled at fixed intervals~\citep{zhang2026agentic,zhang2026darwin,weng2026group} or triggered by observable signals such as error rate, uncertainty, and distribution changes~\citep{xiao2024beyond,chen2026test,gu2026beyond}. These strategies provide practical adaptation criteria, but only indirect evidence of whether evolving the model at a given moment will improve future behavior. Outcome-level signals characterize how the current policy handles recent experience, yet they do not reveal whether that experience contains reusable structure that can support future tasks~\citep{xiong2024watch,song2024trial}. As a result, interaction histories with similar observed outcomes may differ substantially in their value for model evolution~\citep{peng2025regenesis, lin2026beyond}. Errors may arise from unrelated examples with little shared structure, whereas stable accuracy may conceal recurring reasoning patterns that the agent repeatedly reconstructs~\citep{didolkar2025metacognitive}. Recent advances in adaptive and latent reasoning expose richer process-level information about how answers are formed~\citep{hao2025training,zhu2025reasoning,yuan2026verify}. This information may reveal reusable reasoning structure in accumulated experience, but it remains insufficient to determine whether the model should evolve at the current moment. Update timing is therefore inherently comparative: evolving now must be evaluated against continuing with the current model while retaining the option to evolve after further experience~\citep{piaseczny2025rccda,gao2026a}. This leads to our key question: \textit{How can a long-running LLM agent determine whether evolving now will yield greater future benefit than waiting?}

To address these limitations, we introduce \textsc{Latch}, a selective evolution framework built on \textbf{lat}ent reasoning traje\textbf{c}tories and deep-to-s\textbf{h}allow corrections. \textsc{Latch} combines trajectories collected during normal operation with corrections revealed by deeper reasoning over past queries, and assesses whether these corrections can be jointly realized through a shared change to the reasoning adapter. This evidence is used to predict the finite-horizon advantage of evolving now over waiting, with supervision from paired update--wait continuations that capture both future task performance and capability retention. When evolution is favored, \textsc{Latch} performs on-policy self-distillation (OPSD), using the deeper reasoning path to supervise the shallow policy while experience replay preserves previously acquired capabilities. Our contributions are summarized as follows:
\begin{itemize}
\item We formulate selective self-evolution as an update--wait decision, recognizing that current difficulty alone does not determine whether a parameter update is more valuable now than after further experience has accumulated.
\item We introduce \textsc{Latch}, which combines latent trajectory encoding, deep-to-shallow correction diagnostics, shared parameter realizability, and finite-horizon advantage prediction to trigger on-policy self-distillation at selected decision points.
\item We conduct extensive experiments across various benchmarks, showing that \textsc{Latch} improves cumulative task utility and capability retention via selective evolution.
\end{itemize}

\section{Related Work} \label{sec:related-work}
\subsection{Continual Adaptation and Self-Evolving LLM Agents}
LLM agents increasingly retain information from prior interactions and leverage accumulated experience to improve subsequent behavior~\citep{xiong2026memory,yu2026agentic,yang2026towards}. Existing approaches broadly follow two directions. External memory, reflection, and retrieval mechanisms reuse prior trajectories without modifying model parameters~\citep{dai2026recmem,yuan2026learning}, whereas self-training, feedback-driven refinement, and test-time adaptation update the model itself, allowing experience to alter the underlying policy rather than only its context~\citep{yang2026evotool,wu2026beyond}. Continual-learning methods further employ replay, regularization, and parameter-efficient adaptation to incorporate new knowledge while mitigating interference with previously acquired capabilities~\citep{feng2026forever,qiao2026merge,xiao2026meta}. More recent work studies when such adaptation should occur, using periodic consolidation or selective triggers based on errors, uncertainty, novelty, and distribution change~\citep{wu2026beyond}.

Despite this progress, update timing still relies largely on predefined schedules or observable proxies of current difficulty. These signals can identify challenging experiences, but not whether adapting will improve future behavior. Since waiting allows evidence to accumulate, the decision is inherently sequential. Existing approaches offer limited guidance on the value of adapting now versus later.

\subsection{Latent Reasoning and Reasoning Internalization}
Recent work on LLM agents increasingly focuses on improving the reasoning underlying their decisions rather than only final outputs. Chain-of-thought prompting, sampled deliberation, verifier-guided search, and inference-time scaling improve reasoning by allocating additional inference-time computation~\citep{wei2022chain,li2026trajectories,snell2025scaling}. Latent-reasoning methods instead perform part of this computation through recurrent hidden-state transitions, continuous thought representations, or adaptive latent depth~\citep{geiping2025scaling,du2026enabling}. Reasoning distillation internalizes stronger reasoning behavior by transferring capabilities from deeper or more capable processes into efficient student policies~\citep{lee2025steper,kang2025distilling,yang2025supercorrect}. On-policy variants supervise the student on states or prefixes induced by its own behavior, reducing the mismatch between training and deployment trajectories~\citep{agarwal2024policy,zhao2026self}.

Despite this progress, latent reasoning and reasoning distillation mainly prioritize improving inference efficiency or transferring stronger reasoning into a target model. They provide limited guidance on when to incorporate such experience during long-horizon agent operation. Richer or more effective reasoning does not itself indicate whether adapting the model now will improve future behavior.

\begin{figure*}[t]
\centerline{\includegraphics[width=0.96\textwidth, trim=0 0 0 0,clip]{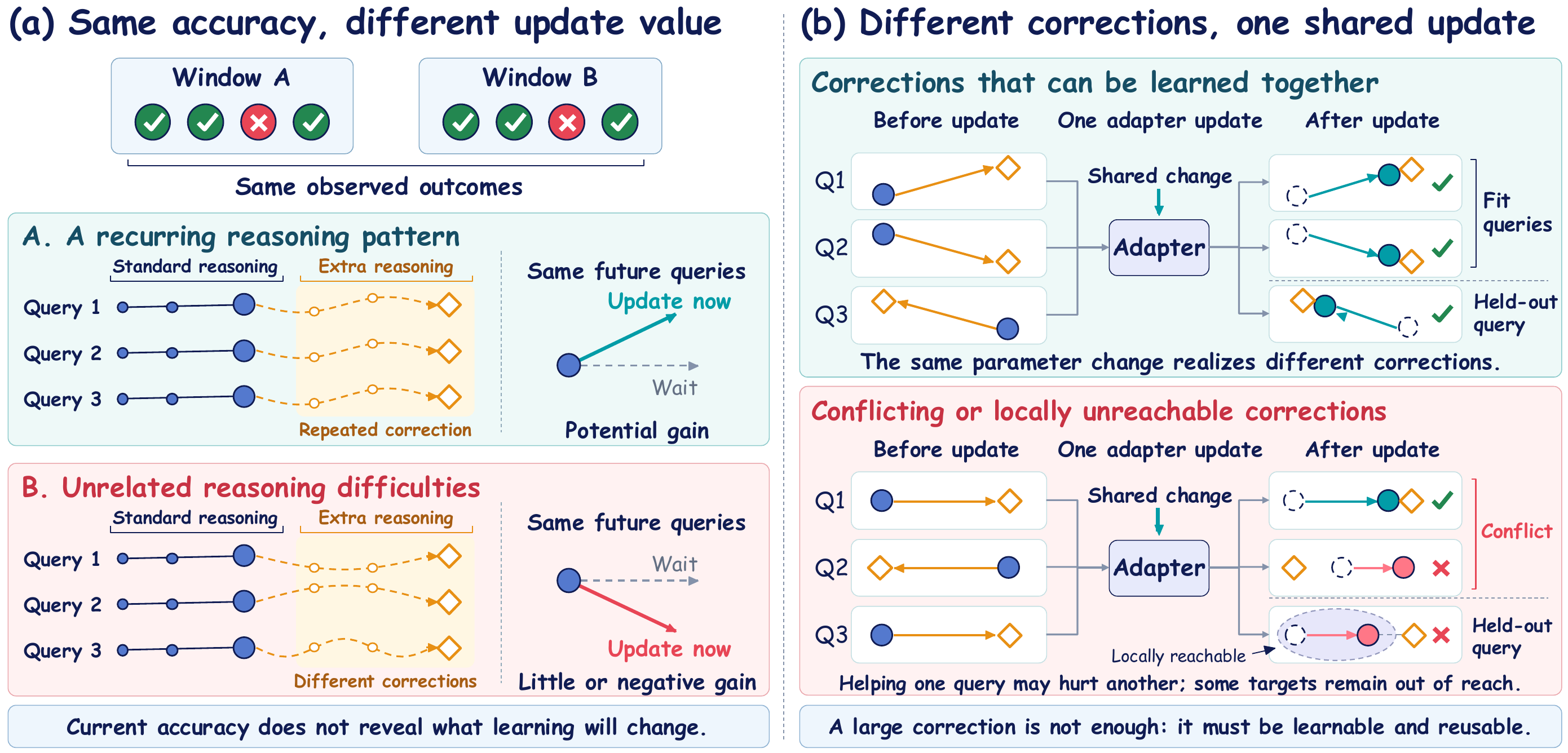}}
\caption{(a) Experience windows with identical observed accuracy can differ in recurring reasoning patterns and potential update benefits. (b) A shared adapter update can realize query-specific corrections, whereas conflicting corrections or locally unreachable targets limit consolidation.}
\label{observations}
\vspace{-12pt}
\end{figure*}

\section{Observations}
We introduce two observations that motivate when accumulated experience warrants a parameter update, as illustrated in Figure~\ref{observations}, demonstrating why similar observable outcomes can have different update values and how distinct latent corrections may admit a shared parameter change.

\textbf{Observation 1: Similar outcomes can imply different evolution advantages.}
Observable signals such as task outcomes, confidence, and recent error rates characterize current performance, but do not reveal how the policy would change after adaptation. Two experience windows with similar accuracy may therefore support different evolution decisions. One may exhibit a recurring reasoning pattern whose consolidation benefits subsequent queries, whereas the other may consist of unrelated difficulties with little reusable structure. Thus, comparable observable performance does not necessarily imply comparable evolution advantage.

\textbf{Observation 2: Useful latent corrections admit a shared parameter update.}
Additional reasoning may reveal corrections that are not captured by the agent's usual reasoning process, but their presence alone does not justify model evolution. Useful corrections should be compatible across queries and admit a shared change in the trainable parameters. If multiple corrections can be approximated by the same local parameter change, they may be jointly internalized; conflicting or locally unreachable corrections instead limit reusable adaptation. Thus, useful corrections should be jointly compatible and locally realizable in parameter space.

\begin{figure*}[t]
\centerline{\includegraphics[width=0.97\textwidth, trim=0 5 0 0,clip]{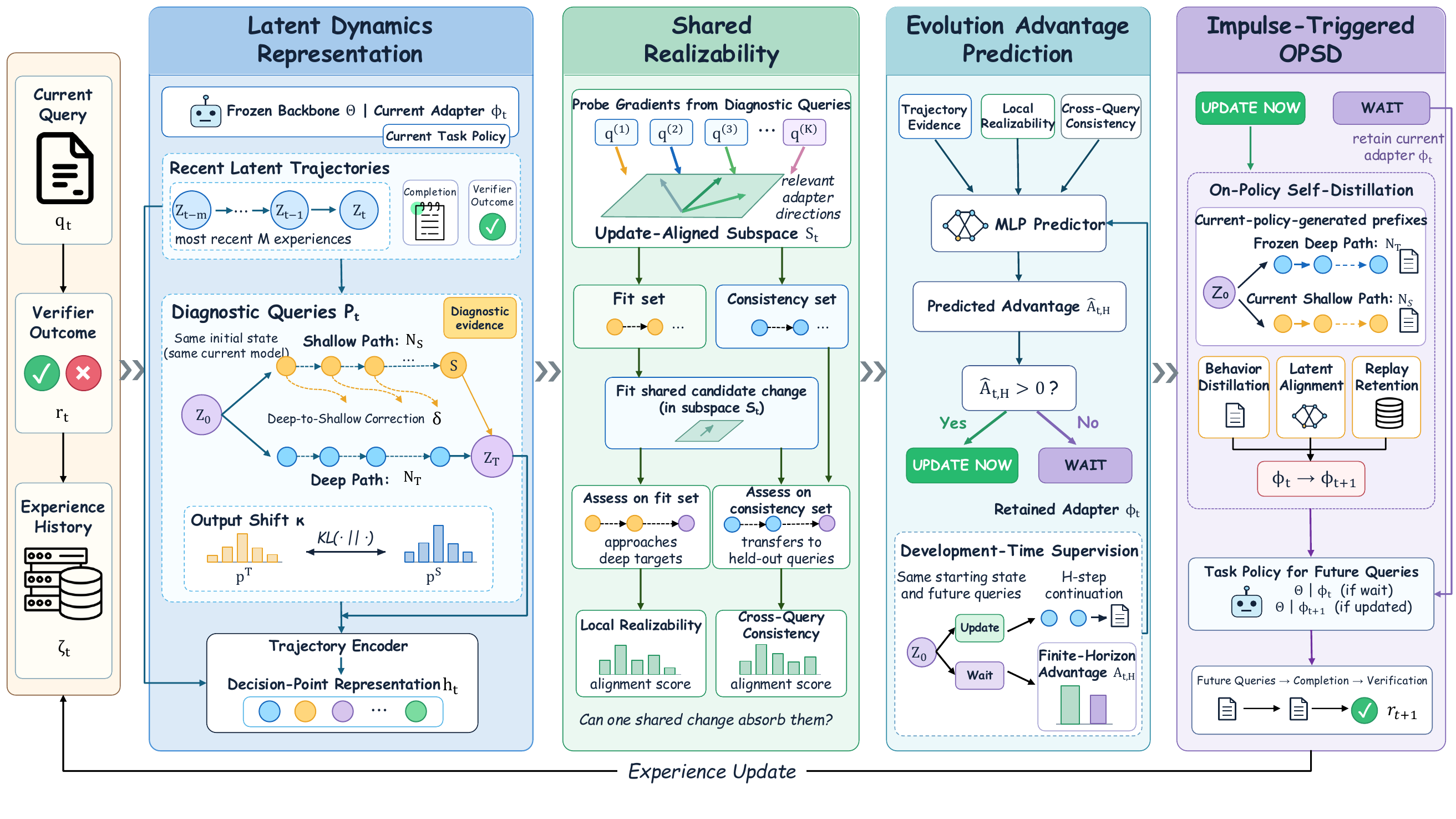}}
\caption{An overview of our proposed framework, \textsc{Latch}. The diagram illustrates latent dynamics representation, shared realizability assessment, evolution advantage prediction, impulse-triggered on-policy self-distillation, and the feedback loop through subsequent agent experience.}
\label{framework}
\vspace{-6pt}
\end{figure*}

\section{Methodology} \label{method}
In this section, we present our framework in Figure~\ref{framework}. We formulate self-evolution as an update--wait decision in \S~\ref{formulation}, characterize latent reasoning dynamics and deep-to-shallow corrections in \S~\ref{latent_representation}, predict finite-horizon evolution advantage from trajectory evidence and parameter realizability in \S~\ref{sec:update-value}, and realize selected updates through impulse-triggered on-policy self-distillation in \S~\ref{sec:selective-update}.

\subsection{Problem Formulation} \label{formulation}
We consider a temporally ordered stream of queries $\{x_t\}_{t=1}^{T}$. Let $\theta_t$ denote the parameters of the agent at time step $t$. Given a query $x_t$, the agent performs multi-step latent reasoning and generates a completion $y_t\sim\pi_{\theta_t}(\cdot\mid x_t)$. A task-provided verifier $\mathcal{V}$ then evaluates the generated completion and returns a task outcome $r_t=\mathcal{V}(x_t, y_t, I_t)$, where $I_t$ denotes the task-specific information required to determine correctness. For verifiable reasoning tasks, $\mathcal{V}$ may compare the generated answer with a reference solution, apply a deterministic validation rule, or use another task-defined correctness criterion. We denote by $\zeta_t$ the experience available up to time $t$, including historical queries, latent reasoning trajectories, generated completions, and verifier outcomes, which evolves with the task policy, as updates to $\theta_t$ affect the trajectories and outputs generated for subsequent queries. At each decision point, the evolution policy determines whether the agent should update. After the current query has been completed and evaluated, the policy observes $(\theta_t,\zeta_t)$ and selects a meta-action $a_t\in \{0,1\}$, where $a_t=0$ denotes \texttt{wait} and $a_t=1$ denotes \texttt{update}. Let $\mathcal{U}$ be a parameter-update operator that learns from experience available at the decision point. The agent evolves by
\begin{align}
\theta_{t+1} = \theta_t + a_t [ \mathcal{U}(\theta_t;\zeta_t) - \theta_t],  \label{parameter_transition}
\end{align}
which determines whether the accumulated experience is sufficiently valuable to justify an update, accounting for expected benefits on future queries and effects on previously acquired capabilities.
This formulation separates the evolution decision from the update operator: the evolution policy determines whether the accumulated experience justifies an update, while \(\mathcal U\) specifies how the parameters evolve once an update is triggered.

\subsection{Latent Dynamics Representation} \label{latent_representation}
We instantiate the agent parameters $\theta_t$ as a frozen backbone $\Theta$ and a trainable reasoning adapter $\phi_t$, yielding the task policy $\pi_{\Theta,\phi_t}$, where the backbone provides the latent-state interface and decoder, while the adapter controls the iterative reasoning transition. For a query $x_i$, let $\phi_i$ denote the reasoning adapter active when the query arrives, and let $Z_i^{(0)}$ be the initial latent state obtained from the backbone representation of $x_i$. The shallow task policy evolves the latent state for $N_S$ steps:
\begin{align}
Z_i^{(n+1)} = F_{\Theta,\phi_i}(Z_i^{(n)};x_i), \quad n=0,\ldots,N_S-1,
\label{eq:latent-transition}
\end{align}
where $F (\cdot)$ denotes the shared latent transition. The resulting sequence $\{Z_i^{(0)},\ldots, Z_i^{(N_S)}\}$ records the internal reasoning trajectory that precedes the completion and is retained as part of the agent's experience $\zeta_t$. To characterize the reasoning dynamics observed, the trajectory encoder processes the most recent recorded sequences in temporal order and summarizes how their latent states evolve across reasoning steps. These recorded trajectories characterize the latent dynamics induced by the deployed policy, but fail to reveal how the same queries would be processed under increased reasoning depth. At decision point $t$, we therefore sample a small diagnostic set $\mathcal P_t$ from the accumulated history $\zeta_t$ and reevaluate each query under the current adapter $\phi_t$. For each $i\in\mathcal P_t$, the model executes both the standard $N_S$-step path and a deeper $N_T$-step path, where $N_T>N_S$. Let $Z_i^{S,n}(\phi_t)$ denote the shallow state at step $n$, with $Z_i^S(\phi_t)=Z_i^{S,N_S}(\phi_t)$ denoting its terminal state, and let $Z_i^T(\phi_t)$ denote the terminal state of the deep path. The operator $\operatorname{Proj}$ maps normalized latent states into a shared diagnostic space through a fixed row-orthogonal projection. We use the deep terminal state as the reference for measuring corrections along the shallow reasoning path:
\begin{align} \label{delta}
\delta_{i,n} = \operatorname{sg}(\operatorname{Proj}(Z_i^T(\phi_t))) - \operatorname{Proj}(Z_i^{S,n}(\phi_t)), \quad n=0,\ldots,N_S, \quad \delta_i = \delta_{i,N_S},
\end{align}
where $\operatorname{sg}$ denotes stop-gradient. The profile $\{\delta_{i,0},\ldots,\delta_{i,N_S}\}$ captures how the discrepancy between shallow and deep reasoning evolves along the shallow path, while the terminal correction $\delta_i$ represents the latent displacement between the shallow and deep terminal states. Since latent differences need not induce corresponding behavioral changes, we additionally compare the next-token distributions of the deep and shallow paths under the same token prefixes:
\begin{align}
\kappa_i = \operatorname{Avg}_{j} D_{\mathrm{KL}}(\operatorname{sg}(p_{i,j}^{T,\tau}) \Vert p_{i,j}^{S,\tau}(\phi_t)),
\label{eq:diagnostic-output-shift}
\end{align}
where $p_{i,j}^{T,\tau}$ and $p_{i,j}^{S,\tau}(\phi_t)$ denote the temperature-scaled next-token distributions of the deep and shallow paths under the shared prefix, $\operatorname{Avg}_{j}$ averages over token positions, and $\tau$ is the temperature parameter. The resulting $\kappa_i$ quantifies the output-level discrepancy induced by increased reasoning depth under the current adapter. A lightweight sequence encoder maps each latent trajectory to a query-level representation. For diagnostic queries, the representation additionally incorporates the correction profile and $\kappa_i$. A cross-query attention layer then aggregates the most recent $M$ query representations together with their observed outcomes:
\begin{align}
h_t = \operatorname{TrajEnc}_{\psi}(\zeta_t, \{\delta_{i,0:N_S},\kappa_i\}_{i\in\mathcal{P}_t}).
\label{eq:checkpoint-representation}
\end{align}
where $\psi$ denotes the learnable parameters of the trajectory encoder. The resulting representation $h_t$ combines latent dynamics observed during normal operation with corrections revealed by deeper reasoning, providing trajectory-level evidence for evolution advantage prediction.

\subsection{Evolution Advantage Prediction} \label{sec:update-value}
The deep-to-shallow corrections characterize the changes induced by additional latent reasoning. We next examine whether these corrections can also be induced through changes to the reasoning adapter.  For a candidate adapter $\phi$, let $Z_i^S(\phi)$ denote the terminal state obtained by running the same $N_S$-step shallow path on query $i$. We define $\kappa_i(\phi)$ by replacing the shallow distribution in Eq.~(\ref{eq:diagnostic-output-shift}) with $p_{i,j}^{S,\tau}(\phi)$, such that $\kappa_i(\phi_t)=\kappa_i$. For each $i\in\mathcal{P}_t$, we define the probe objective as
\begin{align}
\mathcal{L}_i^{\mathrm{p}}(\phi) = \tau^2\kappa_i(\phi) + \left\| [\operatorname{Proj}(Z_i^S(\phi)) - \operatorname{Proj}(Z_i^S(\phi_t))] - \delta_i \right\|_2^2,
\label{eq:probe-loss}
\end{align}
where the first term encourages the candidate shallow path to match the current deep path at the output level, while the bracketed difference captures the latent displacement induced by moving from $\phi_t$ to $\phi$ and matches it to the target correction $\delta_i$. The deep-path distribution and correction target are fixed, so gradients are taken only through the shallow path.

We use the probe gradients across diagnostic queries to construct a low-dimensional local update subspace $S_t$ that captures their dominant shared parameter directions. Let $J_\phi$ denote the Jacobian with respect to the adapter parameters. The first-order response of query $i$ within this subspace is $G_i = \left. J_{\phi}\!\left[ \operatorname{Proj}(Z_i^S(\phi)) \right] \right|_{\phi=\phi_t}S_t$. For a subspace coordinate $u$, $G_i u$ approximates the latent correction locally induced on query $i$, while $\delta_i$ is its target correction. We partition the diagnostic queries into a fitting subset $\mathcal A$ and a disjoint consistency subset $\mathcal C$ to assess whether a shared parameter change can account for the observed corrections beyond the queries used to estimate it. For any $\mathcal S\subseteq\mathcal P_t$, we define the correction fitting error and the shared local change as
\begin{align}
E_{\mathcal S}(u) = \operatorname{Avg}_{i\in\mathcal S} \left\|G_i u-\delta_i\right\|_2^2, \ u_t^\star = \arg\min_{\|u\|_2\leq\epsilon} E_{\mathcal A}(u),
\end{align}
where $\epsilon$ limits the fit to the local regime, and $u_t^\star$ serves as a diagnostic of whether a common parameter change can explain the observed corrections. To determine whether updating is preferable to waiting, we construct two branches and fix their first actions to $a_t=1$ and $a_t=0$. Both branches then process the same query stream for $H$ subsequent batches under a shared continuation policy. Let $r_s^{\mathrm{ret}}$ denote the mean verifier outcome on a fixed retention set at time $s$. For a prescribed first action $a$, we define the finite-horizon return and its associated evolution advantage as
\begin{align}
\! \mathcal J_{t,H}(a) = \mathbb{E}\left[ \frac{1}{H}\sum\nolimits_{k=1}^{H}r_{t+k} - (r_t^{\mathrm{ret}}-r_{t+H}^{\mathrm{ret}})
\mid \theta_t,\zeta_t,a_t=a \right], A_{t,H} = \mathcal J_{t,H}(1)-\mathcal J_{t,H}(0),
\label{eq:evolution-advantage}
\end{align}
where $\mathcal J_{t, H}(a)$ measures future task performance while accounting for capability degradation over the same horizon. Since the wait branch may still trigger an update at later decision points, $A_{t,H}>0$ indicates that updating at the current decision point is preferable to postponing the update. We use this paired advantage as the supervision target for a lightweight predictor based on the evidence available at the current decision point:
\begin{align}
\widehat A_{t,H} = \operatorname{MLP}_{\omega}(h_t, \underbrace{E_{\mathcal A}(0)-E_{\mathcal A}(u_t^\star)}_{\text{local realizability}}, \underbrace{E_{\mathcal C}(0)-E_{\mathcal C}(u_t^\star)}_{\text{cross-query consistency}}).
\label{eq:predicted-evolution-advantage}
\end{align}

\subsection{Impulse-Triggered On-Policy Self-Distillation} \label{sec:selective-update}
The evolution policy triggers OPSD when the predicted finite-horizon advantage favors an immediate update, $a_t = \mathbf{1} [\widehat A_{t, H}>0]$. Otherwise, the adapter is retained until the next decision point. The zero boundary follows directly from the advantage definition in Eq.~(\ref{eq:evolution-advantage}), without introducing an additional decision threshold. Once triggered, OPSD samples historical queries from $\zeta_t$ and has the shallow student regenerate completions at each optimization step, forming an on-policy batch $\mathcal O_\phi$. The teacher and student share the same query and initial latent state, but operate at different reasoning depths: $Z^T = F_{\Theta,\bar\phi}^{[N_T]}(Z^{(0)};x)$, $Z^S(\phi) = F_{\Theta,\phi}^{[N_S]}(Z^{(0)};x)$, where $N_T > N_S$, $[\cdot]$ denotes repeated latent transitions, and $\bar\phi$ is a frozen copy of the adapter $\phi_t$. The teacher operates on student-generated prefixes and provides both next-token distributions and terminal latent targets. As the student changes during optimization, completions are resampled at each step to keep the supervision aligned with its current policy. Let $p_j^{T,\tau}$ and $p_j^{S,\tau}(\phi)$ denote the temperature-scaled teacher and student distributions at position $j$ under the same student-generated prefix. Here, $\operatorname{Avg}^{\mathrm{tok}}$ averages first over tokens within each completion and then over the batch. The behavioral distillation loss is
\begin{align}
\mathcal L_{\mathrm{b}}(\phi) = \operatorname{Avg}_{\mathcal O_\phi}^{\mathrm{tok}} \left[ \tau^2D_{\mathrm{KL}}( \operatorname{sg}(p_j^{T,\tau}) \Vert p_j^{S,\tau}(\phi)) \right],
\label{eq:behavior-distillation}
\end{align}
which transfers the deeper path's predictive behavior under the student's own prefixes. We further align the terminal latent states in the same diagnostic projection space:
\begin{align}
\mathcal L_{\mathrm{lat}}(\phi) = \operatorname{Avg}_{\mathcal O_\phi}^{\mathrm{qry}} \left[\|\operatorname{Proj}(Z^S(\phi)) - \operatorname{sg}(\operatorname{Proj}(Z^T))\|_2^2 \right],
\label{eq:latent-distillation}
\end{align}
where $\operatorname{Avg}^{\mathrm{qry}}$ averages over sampled queries. This term encourages the shallow path to approximate the deep terminal representation within its limited reasoning depth. To retain previously acquired behavior, we maintain a replay memory $\mathcal R_t$ of verified agent-generated completions. On their recorded prefixes, the shallow student minimizes
\begin{align}
\mathcal{L}_{\mathrm{r}}(\phi) = -\operatorname{Avg}_{\mathcal R_t}^{\mathrm{tok}} [\log p_j^S(y_j^\star;\phi)],
\label{eq:retention-loss}
\end{align}
where $p_j^S(y_j^\star;\phi)$ is the conditional probability assigned to replay token $y_j^\star$ under its corresponding prefix. The complete update objective is
\begin{align}
\mathcal L_{\mathrm{OPSD}}(\phi) = \mathcal L_{\mathrm{b}}(\phi) + \alpha\mathcal L_{\mathrm{lat}}(\phi) + \beta\mathcal{L}_{\mathrm{r}}(\phi),
\label{eq:opsd-objective}
\end{align}
where $\alpha$ and $\beta$ control latent distillation and capability retention, respectively. 

\section{Experiments}

\subsection{Experimental Setups}
\textbf{Datasets.}
We evaluate on seven benchmarks covering mathematical reasoning, code generation, general reasoning, and multi-hop question answering. \textbf{GSM8K}~\citep{cobbe2021training} contains grade-school math word problems, while \textbf{MATH}~\citep{hendrycks2measuring} covers competition-level mathematics across diverse domains. For code generation, we use \textbf{HumanEval+} and \textbf{MBPP+} from EvalPlus~\citep{liu2023your}, which extend HumanEval~\citep{chen2021evaluating} and MBPP~\citep{austin2021program} with substantially expanded unit tests. \textbf{BBH}~\citep{suzgun2023challenging} comprises challenging BIG-Bench reasoning tasks. \textbf{HotpotQA}~\citep{yang2018hotpotqa} evaluates multi-hop QA over multiple documents under the distractor setting. \textbf{MuSiQue}~\citep{trivedi2022musique} evaluates compositional multi-hop reasoning through connected single-hop steps. \textbf{SWE-bench}~\citep{ICLR2024_swebench} evaluates repository-level code modifications for real-world GitHub issues using the Verified subset. \textbf{WebArena}~\citep{ICLR2024_webarena} evaluates multi-step web interaction on realistic websites. \textbf{AppWorld}~\citep{trivedi-etal-2024-appworld} evaluates interactive coding and API use across multiple applications on the Test-Normal split.

\textbf{Baselines.}
We compare \textsc{Latch} with five update-timing baselines and four experience-learning methods. \textsc{Vanilla} processes the query stream without updates. \textsc{Periodic} updates at fixed intervals, \textsc{Always} updates at every decision point, \textsc{Random} at randomly selected points, and \textsc{Early} near the beginning of the stream. \textsc{ACE}~\citep{zhang2026agentic} incrementally refines a contextual playbook from agent experience. \textsc{ReMe}~\citep{cao2026remember} builds procedural memory for future tasks. \textsc{MaTTS}~\citep{ouyang2026reasoningbank} combines memory-based learning with additional test-time exploration and consolidates resulting trajectories into reusable memory. \textsc{EvolveR}~\citep{wu2026from} distills interaction trajectories into strategic principles to evolve the agent policy.

\begin{table*}[t]
\centering
\caption{Performance of \textsc{Latch} and other baselines on various tasks and backbones. The best result in each column is marked in \textbf{bold}.}
\renewcommand\arraystretch{0.9}
\resizebox{1.0\textwidth}{!}{
\begin{tabular}{c|c|c|c|c|c|cc|cc}
\toprule[1.2pt]
\multirow{2}{*}{\multirowcell{1.5}{\centering\textbf{Methods}}} & \multicolumn{1}{c|}{\centering\textbf{GSM8K}} & \multicolumn{1}{c|}{\centering\textbf{MATH}} & \multicolumn{1}{c|}{\centering\textbf{HumanEval+}} & \multicolumn{1}{c|}{\centering\textbf{MBPP+}} & \multicolumn{1}{c|}{\centering\textbf{BBH}} & \multicolumn{2}{c|}{\centering\textbf{HotpotQA}} & \multicolumn{2}{c}{\centering\textbf{MuSiQue}} \\ \cmidrule[0.5pt](l{1pt}r{0pt}){2-10}

& EM $\uparrow$ & EM $\uparrow$ & Pass@1 $\uparrow$ & Pass@1 $\uparrow$ & Acc(\%) $\uparrow$ & EM $\uparrow$ & F1 $\uparrow$ & EM $\uparrow$ & F1 $\uparrow$ \\ \cmidrule[0.8pt](l{1pt}r{0pt}){1-10}

\rowcolor[gray]{0.92} \multicolumn{10}{c}{\textit{LLaMA-3.1-8B}} \\

    \textsc{Vanilla}  & 78.1 & 41.4 & 59.8 & 61.4 & 58.2 & 34.5 & 43.7 & 23.4 & 34.2 \\ 
    \textsc{Periodic} & 78.7 & 42.9 & 60.4 & 61.9 & 59.2 & 35.1 & 44.2 & 23.9 & 35.4 \\

    \textsc{Always}   & 82.2 & 47.8 & 64.7 & 66.1 & 62.3 & 39.1 & 48.5 & 29.4 & 40.2  \\
    
    \textsc{Random}   & 78.4 & 42.7 & 59.1 & 62.6 & 58.5 & 35.8 & 43.9 & 23.7 & 35.3 \\
    
    \textsc{Early}    & 79.2 & 43.4 & 61.0 & 62.4 & 59.1 & 35.7 & 44.8 & 24.4 & 36.0 \\
    
    \textsc{ACE}      & 80.3 & 44.5 & 60.4 & 62.7 & 60.2 & 39.2 & 48.3 & 28.0 & 39.3 \\
    
    \textsc{ReMe}     & 79.5 & 43.8 & 60.9 & 63.2 & 60.8 & 40.3 & 49.1 & 29.1 & 41.4 \\
    
    \textsc{MaTTS}    & 83.6 & 49.2 & 65.2 & 67.4 & 63.6 & 39.1 & 48.4 & 28.4 & 40.9 \\
    
    \textsc{EvolveR}  & 81.5 & 46.8 & 62.8 & 64.9 & 62.7 & 41.8 & 51.0 & 30.5 & 42.7  \\ \midrule[0.8pt]
    
    \textsc{Latch} & \textbf{88.2} & \textbf{53.6} & \textbf{69.4} & \textbf{70.5} & \textbf{67.9} & \textbf{44.3} & \textbf{52.8} & \textbf{32.5} & \textbf{43.6}   \\ \midrule[0.8pt]

\rowcolor[gray]{0.92} \multicolumn{10}{c}{\textit{Qwen3.8-27B}} \\

    \textsc{Vanilla}  & 92.3 & 75.2 & 79.3 & 76.2 & 77.6 & 50.4 & 59.3 & 40.6 & 50.6 \\
    
    \textsc{Periodic} & 92.7 & 75.8 & 80.5 & 76.7 & 78.1 & 51.1 & 60.1 & 41.3 & 51.4 \\

    \textsc{Always}   & 94.2 & 78.6 & 84.3 & 80.6 & 82.7 & 55.9 & 64.8 & 50.2 & 59.8 \\ 
    
    \textsc{Random}   & 92.5 & 75.5 & 79.9 & 76.5 & 77.9 & 50.8 & 59.8 & 41.0 & 51.1 \\
    
    \textsc{Early}    & 93.0 & 76.5 & 81.1 & 77.2 & 78.7 & 51.8 & 60.8 & 42.0 & 52.2 \\
    
    \textsc{ACE}      & 93.2 & 77.2 & 80.5 & 78.0 & 79.8 & 56.0 & 64.5 & 46.2 & 56.8 \\
    
    \textsc{ReMe}     & 92.9 & 76.8 & 81.1 & 78.6 & 80.2 & 57.1 & 65.5 & 47.4 & 58.0 \\
    
    \textsc{MaTTS}    & 94.5 & 81.5 & 85.4 & 83.1 & 84.0 & 56.3 & 65.0 & 46.7 & 57.2 \\
    
    \textsc{EvolveR}  & 93.7 & 79.6 & 83.5 & 80.4 & 82.0 & 59.4 & 68.1 & 49.6 & 60.3 \\ \midrule[0.8pt]
        
    \textsc{Latch} & \textbf{96.8} & \textbf{83.5} & \textbf{88.4} & \textbf{86.2} & \textbf{87.9} & \textbf{62.4} & \textbf{71.2} & \textbf{53.9} & \textbf{63.1}   \\ 

\bottomrule[1.2pt]
\end{tabular}}
\label{overall_performance}
\vspace{-8pt}
\end{table*}

\textbf{Evaluation Metrics.}
We use benchmark-specific metrics for task performance. GSM8K and MATH are evaluated by exact match (EM) on normalized final answers, HumanEval+ and MBPP+ by Pass@1 under the EvalPlus test suites, and BBH by accuracy (Acc.). For HotpotQA and MuSiQue, we report both exact match and token-level F1. In the online task stream, each response is evaluated before its outcome is added to the agent's experience or used for subsequent updates. SWE-bench is evaluated by Resolved Rate (RR) under its test-based evaluation, WebArena by Success Rate (SR) based on functional correctness, and AppWorld by Task Goal Completion (TGC), requiring all evaluation tests for a task to pass.

\textbf{Implementation Details.}
We use LLaMA-3.1-8B~\citep{touvron2023llama} and Qwen3.8-27B~\citep{qwen38} as frozen backbones with rank-16 LoRA reasoning adapters. All experiments run in bfloat16 on an NVIDIA RTX PRO 6000 GPU. Each benchmark is organized into an online stream of experience batches. GSM8K examples are grouped by annotated arithmetic operations and reference-solution length, MATH by difficulty level, BBH by task category, HotpotQA by question type, and MuSiQue by reasoning hops; HumanEval+ and MBPP+ use seeded random permutations. Examples are shuffled within groups and batches are interleaved to induce recurring distribution shifts. Each query appears once, all methods share the same stream for a given seed, and an update--wait decision is made after each nonterminal batch. Stream-construction annotations are hidden from the evolution policy. The deployed policy uses $N_S=2$ latent reasoning steps and the deeper path $N_T=4$. At each decision point, the trajectory encoder processes the most recent $M=64$ experiences; we sample $|\mathcal P_t|=16$ diagnostic queries and retain $d=4$ shared parameter directions for local realizability analysis. A sequence encoder with cross-query attention produces the trajectory representation, which a two-layer MLP combines with realizability and consistency signals to predict evolution advantage. The predictor is trained on paired update--wait rollouts from development streams disjoint from online evaluation, using identical future queries and random seeds for both branches. We set $H=2$ experience batches and freeze the predictor during online evaluation. When updating, OPSD resamples student completions at each optimization step and performs eight AdamW steps with effective batch size eight and learning rate $10^{-4}$. We set $\tau=1.5$, $\alpha=0.5$, and $\beta=0.3$ for distillation temperature, latent distillation, and replay, respectively. All update-timing policies share the same backbone and adapter initialization, update operator, teacher construction, on-policy resampling, historical-query sampling, replay-buffer protocols, and optimization settings. They follow identical task streams and feedback protocols, differing only in their update schedules.

\begin{figure*}[t]
\centerline{\includegraphics[width=1.0\textwidth, trim=0 0 0 0,clip]{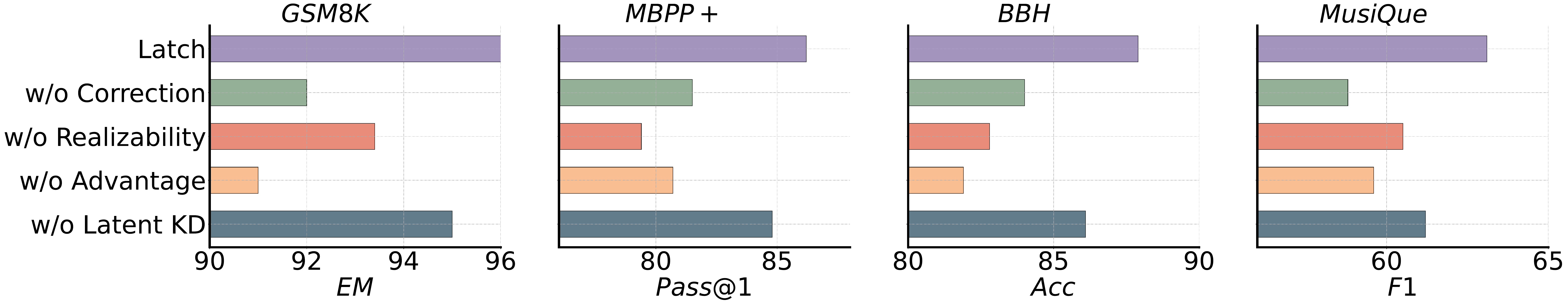}}
\caption{Ablation study across different representative reasoning tasks on Qwen3.8-27B.}
\label{ablation}
\vspace{-10pt}
\end{figure*}

\begin{figure*}[t]
\centering
\subfloat[LLaMA-3.1-8B]{
    \includegraphics[width=0.5\textwidth, trim= 5 5 5 5,clip]{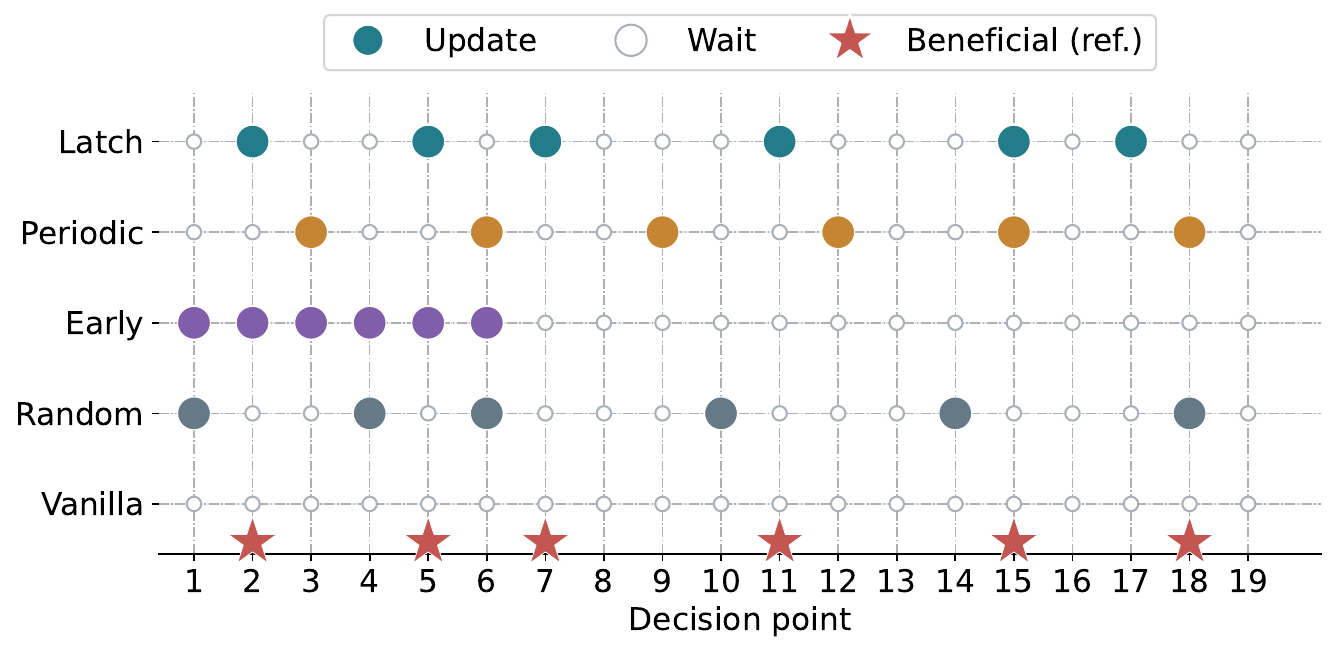}}
\subfloat[Qwen3.8-27B]{
    \includegraphics[width=0.5\textwidth, trim=5 5 5 5,clip]{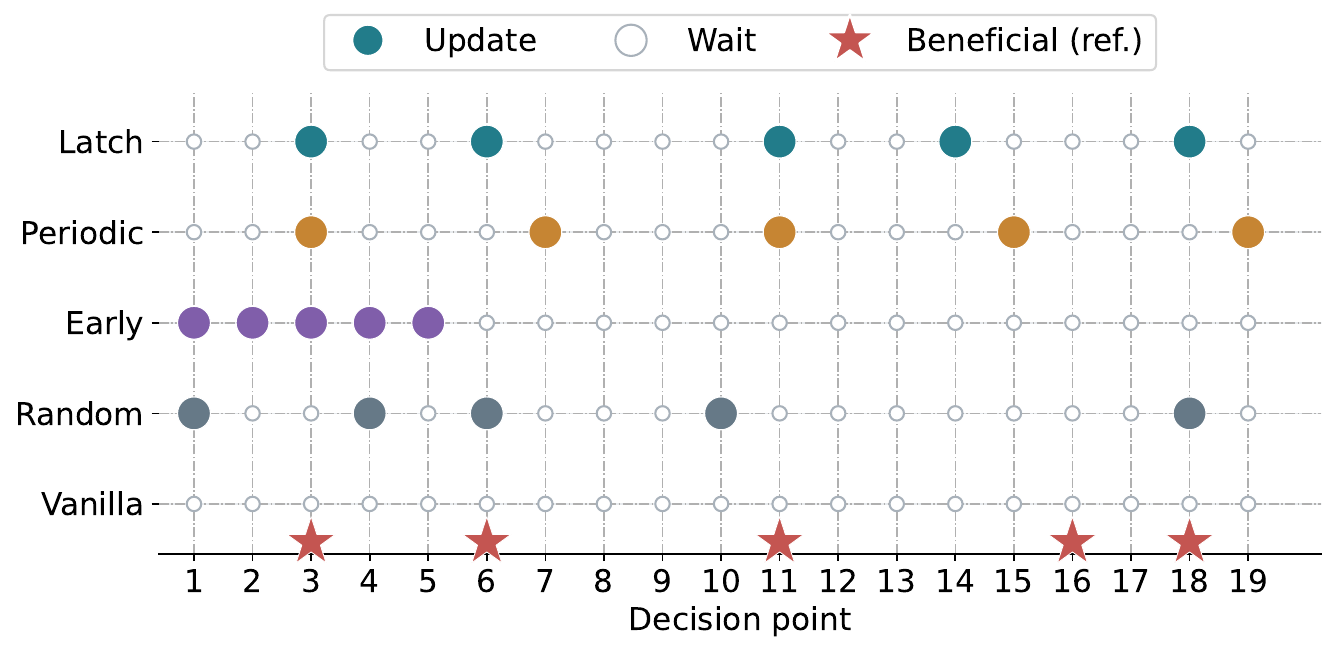}}
\caption{Evolution timing on GSM8K with different backbones.} 
\vspace{-10pt}
\label{evolution_timing}
\end{figure*}

\begin{figure*}[t]
\centering
\subfloat{
    \includegraphics[width=0.25\textwidth, trim= 5 5 5 5,clip]{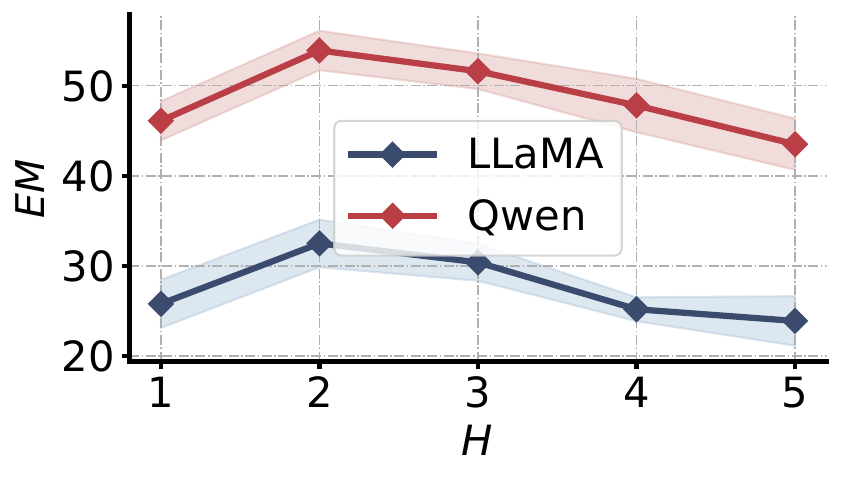}}
\subfloat{
    \includegraphics[width=0.25\textwidth, trim=5 5 5 5,clip]{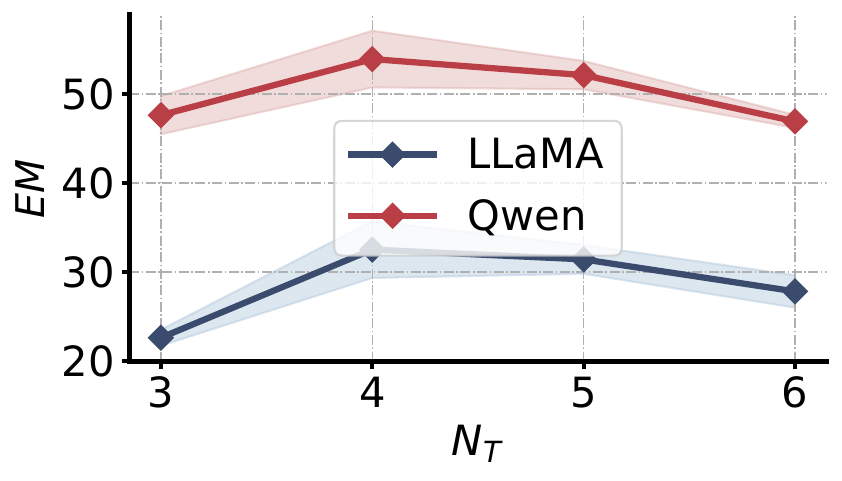}}
\subfloat{
    \includegraphics[width=0.25\textwidth, trim= 5 5 5 5,clip]{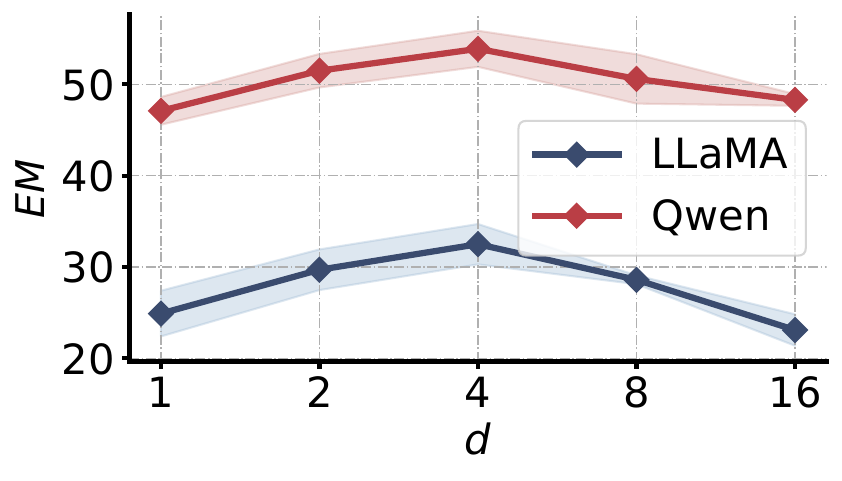}}
\subfloat{
    \includegraphics[width=0.25\textwidth, trim=5 5 5 5,clip]{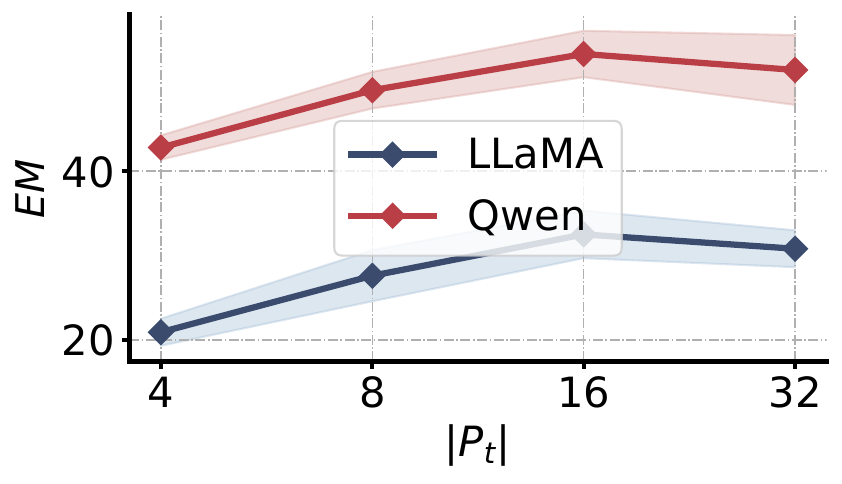}}
\caption{Hyperparameter analysis on MuSiQue under various backbones.} 
\vspace{-13pt}
\label{hyper}
\end{figure*}

\begin{wraptable}{r}{0.68\textwidth}
\centering
\caption{Task performance comparison on long-horizon interactive agent benchmarks across different backbones.}
\renewcommand\arraystretch{1.0}
\resizebox{0.68\textwidth}{!}{
\begin{tabular}{c|c|c|c|c|c|c}
\toprule[1.2pt]
\multirow{2}{*}{\multirowcell{1.5}{\centering\textbf{Methods}}} & \multicolumn{1}{c|}{\centering\textbf{SWE-bench}} & \multicolumn{1}{c|}{\centering\textbf{WebArena}} & \multicolumn{1}{c|}{\centering\textbf{AppWorld}} & \multicolumn{1}{c|}{\centering\textbf{SWE-bench}} & \multicolumn{1}{c|}{\centering\textbf{WebArena}} & \multicolumn{1}{c}{\centering\textbf{AppWorld}}  \\ \cmidrule[0.5pt](l{1pt}r{0pt}){2-7}

& RR(\%) $\uparrow$ & SR(\%) $\uparrow$ & TGC $\uparrow$ & RR(\%) $\uparrow$ & SR(\%) $\uparrow$ & TGC $\uparrow$  \\ \cmidrule[0.8pt](l{1pt}r{0pt}){1-7}

{} & \multicolumn{3}{>{\columncolor[gray]{0.92}}c|}{\textit{LLaMA-3.1-8B}}
   & \multicolumn{3}{>{\columncolor[gray]{0.92}}c}{\textit{Qwen3.8-27B}} \\

    \textsc{Vanilla}  & 10.9 & 12.4 & 18.8 & 25.1 & 27.8 & 33.8  \\ 
    
    \textsc{Periodic} & 12.2 & 14.1 & 20.1 & 27.3 & 29.5 & 35.2 \\
    
    \textsc{Random}   & 11.5 & 13.9 & 19.6 & 26.4 & 28.2 & 34.7 \\
    
    \textsc{Early}    & 12.6 & 14.5 & 20.5 & 27.9 & 30.4 & 35.6 \\
    
    \textsc{ACE}      & 16.7 & 18.6 & 25.8 & 32.8 & 34.5 & 42.4 \\
    
    \textsc{ReMe}     & 18.4 & 20.5 & 27.4 & 34.2 & 36.2 & 45.1 \\
    
    \textsc{MaTTS}    & 19.8 & 22.8 & 26.5 & 36.8 & 39.8 & 43.7 \\
    
    \textsc{EvolveR}  & 19.2 & 21.6 & 28.3 & 35.9 & 38.4 & 46.3 \\ \midrule[0.8pt]
    
    \textsc{Latch} & \textbf{23.5} & \textbf{26.7} & \textbf{31.9} & \textbf{40.5} & \textbf{42.6} & \textbf{50.5}  \\ 

\bottomrule[1.2pt]
\end{tabular}}
\label{interactive_performance}
\end{wraptable}

\subsection{Experimental Results}
We compare our method with a range of baselines across two backbone models and diverse reasoning tasks, as shown in Table~\ref{overall_performance}. \textsc{Latch} consistently achieves the strongest overall performance across mathematical reasoning, code generation, general reasoning, and multi-hop question answering. The gains are preserved across both backbones, indicating that the proposed evolution policy is not tied to a particular model scale or architecture. The comparison with \textsc{Periodic}, \textsc{Random}, \textsc{Early}, and \textsc{Always} highlights the importance of selective update timing. While indiscriminate updating generally improves, \textsc{Latch} consistently achieves better performance by selectively internalizing valuable reasoning experience. \textsc{Latch} also outperforms stronger adaptive and self-evolving baselines, suggesting that update timing benefits from explicitly modeling latent reasoning dynamics, deep-to-shallow corrections, and their parameter realizability rather than relying only on observable outcomes or generic update schedules. The improvements are consistent across heterogeneous task families. On mathematical and general reasoning tasks, \textsc{Latch} benefits from recognizing recurring reasoning patterns that can be consolidated into the model. On code-generation and multi-hop QA benchmarks, where task-specific corrections and longer reasoning dependencies can make indiscriminate updates particularly harmful, selective evolution remains effective. Beyond static reasoning tasks, Table~\ref{interactive_performance} further demonstrates the effectiveness of \textsc{Latch} on long-horizon interactive benchmarks. The consistent advantages suggest that selective evolution also benefits agents operating through multi-step interactions, environment-state transitions, and execution feedback.

\textbf{Ablation Study.}
In Figure~\ref{ablation}, we report ablation results across four representative tasks. Removing deep-to-shallow corrections or evolution advantage prediction generally leads to the largest performance degradation, indicating that effective evolution requires both process-level evidence of missing reasoning and an explicit comparison between updating and waiting. Omitting parameter-space realizability also consistently hurts performance, as the magnitude of a latent correction does not determine whether it can be induced by a shared parameter update. Removing latent distillation yields a smaller but consistent decline, showing that latent-state alignment transfers information beyond output-level distillation. The uniform advantage of the full model indicates that these components address distinct stages of the evolution process.

\textbf{Evolution Decision Analysis.}
Figure~\ref{evolution_timing} compares update decisions across all decision points on GSM8K. The red stars indicate points at which updating has a positive measured advantage on a fixed reference trajectory, rather than optimal decisions shared by all methods. With LLaMA-3.1-8B, \textsc{Latch} updates at five of the six marked points, while with Qwen3.8-27B it updates at four of the five marked points. Its decisions also change across backbones, consistent with an update policy that responds to the current model and its accumulated experience. \textsc{Periodic} and \textsc{Early} updating follow predetermined schedules and overlap with fewer marked points in both settings. This comparison indicates that \textsc{Latch} identifies favorable opportunities on the reference trajectory.

\begin{wraptable}{r}{0.62\textwidth}
\centering
\caption{Efficiency and computational cost on MuSiQue.}
\renewcommand\arraystretch{1.0}
\resizebox{0.62\textwidth}{!}{
\begin{tabular}{ccccccccc} 
\toprule[1.2pt]
\multirow{2.7}{*}{\textbf{Methods}} & \multicolumn{4}{c}{\textbf{LLaMA-3.1-8B}} & \multicolumn{4}{c}{\textbf{Qwen3.8-27B}} \\
\cmidrule(lr){2-5} \cmidrule[0.5pt](lr){6-9}
& \makecell{\textit{Avg.} \\ \textit{Latency} $\downarrow$} & \makecell{\textit{LLM} \\ \textit{Calls}$\downarrow$} & \makecell{\textit{Train} \\ \textit{Cost} $\downarrow$} & \makecell{\textit{Total} \\ \textit{Cost} $\downarrow$} & \makecell{\textit{Avg.} \\ \textit{Latency}$\downarrow$} & \makecell{\textit{LLM} \\ \textit{Calls}$\downarrow$} & \makecell{\textit{Train} \\ \textit{Cost} $\downarrow$} & \makecell{\textit{Total} \\ \textit{Cost} $\downarrow$} \\
\midrule[0.8pt]

\textsc{Vanilla} & 3.42 & 1.00 & --    & 2.30 & 9.68 & 1.00 & --    & 6.50 \\ 

\textsc{Periodic} & 4.84 & 1.24 & 0.88  & 3.25 & 13.49 & 1.24 & 2.31 & 9.06 \\

\textsc{Always} & 7.48 & 1.69 & 2.53 & 5.01 & 22.38 & 1.80 & 7.72 & 15.03 \\

\textsc{Random} & 4.93 & 1.24 & 0.91  & 3.31 & 13.72 & 1.24 & 2.39 & 9.21 \\

\textsc{Early} & 4.59 & 1.24 & 0.76  & 3.08 & 12.96 & 1.24 & 2.02 & 8.70 \\

\textsc{ACE} & 8.91 & 3.00 & 3.34  & 5.98 & 25.83 & 3.00 & 9.61 & 17.34 \\

\textsc{ReMe} & 4.01 & 1.34 & 0.39  & 2.69 & 11.20 & 1.34 & 1.02 & 7.52 \\

\textsc{MaTTS} & 22.84 & 6.00 & 1.07  & 15.33 & 65.37 & 6.00 & 3.08 & 43.89 \\

\textsc{EvolveR} & 31.86 & 9.00 & 15.37 & 21.39 & 89.46 & 9.00 & 45.62 & 60.06 \\ \midrule[0.8pt]

\textsc{Latch} & 4.68 & 1.78 & 0.84 & 3.14 & 13.11 & 1.78 & 2.30 & 8.80 \\
    
\bottomrule[1.2pt]
\end{tabular}}
\label{latency}
\end{wraptable}

\textbf{Hyperparameter Sensitivity.}
We conduct hyperparameter analysis in Figure~\ref{hyper}, evaluating the sensitivity of \textsc{Latch} to four key hyperparameters on MuSiQue across two backbones. Increasing the rollout horizon $H$ first improves performance by providing a more informative estimate of the update--wait consequence, but overly long horizons weaken credit assignment as the effect of the initial action becomes increasingly entangled with subsequent decisions. The teacher depth $N_T$ exhibits a milder trade-off: deeper reasoning initially yields more informative deep-to-shallow corrections, whereas excessive depth enlarges the teacher--student gap and makes these corrections harder to internalize. The subspace dimension $d$ is relatively stable around the default setting, with small values limiting the capacity to capture shared correction directions and large values introducing less consistent parameter directions. The diagnostic set size $|\mathcal P_t|$ is more sensitive when small, since insufficient queries lead to unreliable estimates of shared realizability and cross-query consistency; performance improves as more evidence is incorporated and then gradually saturates.

\begin{wraptable}{r}{0.66\textwidth}
\centering
\caption{Efficiency and computational cost analysis on interactive agent benchmarks under LLaMA-3.1-8B.}
\renewcommand\arraystretch{1.0}
\resizebox{0.66\textwidth}{!}{
\begin{tabular}{ccccccccc} 
\toprule[1.2pt]
\multirow{2.7}{*}{\textbf{Methods}} & \multicolumn{4}{c}{\textbf{SWE-bench}} & \multicolumn{4}{c}{\textbf{WebArena}} \\
\cmidrule(lr){2-5} \cmidrule[0.5pt](lr){6-9}
& \makecell{\textit{Avg.} \\ \textit{Latency} $\downarrow$} & \makecell{\textit{LLM} \\ \textit{Calls}$\downarrow$} & \makecell{\textit{Train} \\ \textit{Cost} $\downarrow$} & \makecell{\textit{Total} \\ \textit{Cost} $\downarrow$} & \makecell{\textit{Avg.} \\ \textit{Latency}$\downarrow$} & \makecell{\textit{LLM} \\ \textit{Calls}$\downarrow$} & \makecell{\textit{Train} \\ \textit{Cost} $\downarrow$} & \makecell{\textit{Total} \\ \textit{Cost} $\downarrow$} \\
\midrule[0.8pt]

\textsc{Vanilla} & 312.5 & 23.6 & --  & 45.2 & 142.4 & 13.8 & --    & 26.7 \\ 

\textsc{Periodic} & 413.6 & 26.1 & 9.6  & 60.5 & 194.9 & 15.9 & 5.2 & 36.6 \\

\textsc{Random} & 421.2 & 26.5 & 10.2  & 61.9 & 207.3 & 16.4 & 5.6 & 37.9 \\

\textsc{Early} & 383.7 & 25.8 & 8.2  & 57.6 & 195.7 & 15.5 & 4.6 & 35.4 \\

\textsc{ACE} & 765.1 & 43.2 & 29.4  & 119.7 & 388.5 & 26.8 & 16.5 & 70.1 \\

\textsc{ReMe} & 364.7 & 27.4 & 4.5  & 54.1 & 177.3 & 16.8 & 2.3 & 32.0 \\

\textsc{MaTTS} & 1563.4 & 98.7 & 11.8  & 207.6 & 982.7 & 48.9 & 6.9 & 104.3 \\

\textsc{EvolveR} & 2208.9 & 86.3 & 121.7 & 307.8 & 1316.9 & 62.5 & 70.3 & 192.7 \\ \midrule[0.8pt]

\textsc{Latch} & 391.5 & 30.2 & 8.1 & 59.3 & 193.6 & 19.6 & 4.5 & 36.2 \\
    
\bottomrule[1.2pt]
\end{tabular}}
\label{efficiency_interactive}
\end{wraptable}

\textbf{Efficiency and Cost Analysis.}
Table~\ref{latency} reports the inference and evolution costs of different methods on MuSiQue. \textsc{Latch} incurs moderate overhead over lightweight update strategies while remaining more efficient than methods that rely on frequent evolution or repeated LLM interactions. Selective triggering reduces latency and training cost by invoking OPSD only when the predicted evolution advantage is positive. This trend is consistent across both backbones, suggesting that the efficiency gain is not model-specific. Combined with the performance gains in Table~\ref{overall_performance}, these results demonstrate a favorable performance--cost trade-off: \textsc{Latch} concentrates additional computation on diagnostic reasoning and model updates when evolution is expected to be beneficial. Table~\ref{efficiency_interactive} further demonstrates that these efficiency gains extend to interactive agent environments. Across SWE-bench and WebArena, \textsc{Latch} achieves a favorable balance between task performance and computational cost, maintaining competitive latency and evolution overhead under complex interaction environments.

\begin{table*}[h]
\centering
\caption{Performance comparison between shallow and deep reasoning paths across online streams on representative benchmarks and different backbones. $\Delta$ denotes the performance improvement of the deep path over the shallow path. }
\renewcommand\arraystretch{1.0}
\resizebox{1.0\textwidth}{!}{
\begin{tabular}{ccccccccc} 
\toprule[1.2pt]
\multirow{2.7}{*}{\textbf{Path}} & \multicolumn{4}{c}{\textit{LLaMA-3.1-8B}} & \multicolumn{4}{c}{\textit{Qwen3.8-27B}} \\
\cmidrule(lr){2-5} \cmidrule[0.5pt](lr){6-9}
& \makecell{\textbf{GSM8K}} & \makecell{\textbf{HumanEval+}} & \makecell{\textbf{BBH}} & \makecell{\textbf{HotpotQA} (F1)} & \makecell{\textbf{GSM8K}} & \makecell{\textbf{HumanEval+}} & \makecell{\textbf{BBH}} & \makecell{\textbf{HotpotQA} (F1)} \\
\midrule[0.8pt]

$N_{s} = 2$ & 88.2 & 69.4 & 67.9 & 52.8 & 96.8 & 88.4 & 87.9 & 71.2 \\ 

$N_{T} = 4$ & 91.7 & 73.5 & 72.1 & 56.5 & 97.6 & 91.3 & 90.7 & 74.4 \\

$\Delta$ & +3.5 & +4.1 & +4.2 & +3.7 & +0.8 & +2.9 & +2.8 & +3.2 \\

\bottomrule[1.2pt]
\end{tabular}}
\label{shallow_deep}
\vspace{-3pt}
\end{table*}

\textbf{Deep–Shallow Reasoning Performance Analysis.}
We compare shallow and deep reasoning paths on identical queries using the same adapter checkpoints throughout online evolution, as shown in Table~\ref{shallow_deep}. The deep path consistently achieves superior task performance across benchmarks and backbones, supporting its role as a stronger supervisory reference for on-policy self-distillation. 

\section{Conclusion}
In this work, we investigate when model evolution is worthwhile for long-horizon LLM agents and introduce \textsc{Latch}, a selective evolution framework based on latent reasoning dynamics. \textsc{Latch} extracts deep-to-shallow reasoning corrections, assesses whether they can be jointly realized through shared parameter changes, and uses these signals to predict the finite-horizon advantage of updating now over waiting. When evolution is triggered, on-policy self-distillation transfers deeper reasoning into the shallow policy while replay preserves prior capabilities. Experiments across diverse reasoning benchmarks and model backbones show that \textsc{Latch} improves cumulative performance and capability retention while reducing unnecessary updates. 

\section*{Acknowledgments}
This work was supported by the UGC General Research Fund no. 17209822, UGC Theme-based Research Scheme T45-701/22-R, and the Innovation and Technology Commission Fund no. ITS/383/23FP from Hong Kong.

\section*{AI use statement}
This work is entirely original and was conducted by the authors. Generative AI tools were not used to produce any content of the work; they were used solely to assist with language refinement and to improve the clarity and quality of the text.


\bibliography{reference}
\bibliographystyle{iclr2027_conference}

\newpage
\appendix

\section{Latent Reasoning Path} \label{app:latent-reasoning}
For an input query, we process its token embeddings with the frozen backbone and use the contextual hidden representation at the final query position to obtain the initial latent state $Z^{(0)}$. The shallow and deep paths start from this same state and apply the transition in Eq.~(\ref{eq:latent-transition}) for $N_S$ and $N_T$ steps, respectively. At each step, the current latent state is appended to the query and preceding latent states as a continuous embedding. We run the backbone on this extended sequence, extract the hidden representation at the newly appended position, and apply the reasoning adapter to obtain the next latent state. Specifically, the online adapter contributes a low-rank residual to this representation at each latent transition; it acts on the recurrent latent state rather than on the backbone's attention or feed-forward projections. The rank-16 reasoning adapter is initialized without offline pre-training using a zero-output residual, with one low-rank factor randomly initialized and the other set to zero. Consequently, the initial adapter introduces no residual, while the frozen backbone performs recurrent latent transitions through the continuous-embedding interface. Subsequent OPSD updates adapt these transitions using accumulated experience, with the backbone remaining frozen throughout. All update-timing methods share the same initial backbone and adapter. After the final step, we append the terminal latent state to the query as a continuous embedding and generate the completion autoregressively with the backbone decoder. For diagnostic comparisons, $\operatorname{Proj}$ is applied to the resulting latent states, including the shallow and deep terminal states. We first apply layer normalization along the hidden dimension, flatten the state, and scale it by the square root of its dimensionality. We then map it into the shared diagnostic space using a projection constructed by drawing a Gaussian matrix and orthogonalizing its columns with QR decomposition. The resulting 128-dimensional diagnostic space is distinct from the four-dimensional parameter-update subspace used for local realizability analysis. This projection is generated once with a fixed random seed and reused across queries, reasoning depths, and update steps.

\section{Decision-Point Evidence Construction} \label{app:decision-evidence}
At a decision point, we retrieve the most recent $M$ experiences and use the shallow latent trajectories recorded when those queries were originally answered. Each trajectory therefore reflects the adapter that was active at the time of the query. To obtain diagnostic evidence under the current adapter $\phi_t$, we select the most recent $|\mathcal P_t|$ queries from the available experience and rerun each query along both the $N_S$-step shallow path and the $N_T$-step deep path. We set $|\mathcal P_t|=16$ and partition these queries into eight fitting queries ($\mathcal A$) and eight disjoint consistency queries ($\mathcal C$) using a fixed-seed random split. The shared parameter change is estimated exclusively on $\mathcal A$ and evaluated on the held-out subset $\mathcal C$ to assess cross-query consistency. These reruns produce the correction profile $\{\delta_{i,n}\}_{n=0}^{N_S}$ defined in \S~\ref{latent_representation}. For the output-level comparison, we generate a completion with the current shallow policy and score its token prefixes with both paths. The prefixes are thus identical in the two evaluations, and their next-token distributions yield $\kappa_i$ in Eq.~(\ref{eq:diagnostic-output-shift}).

To construct $h_t$, the trajectory encoder first summarizes each recorded shallow path from its latent states and their changes across reasoning steps. For a diagnostic query, a separate sequence encoder summarizes its correction profile, and the resulting representation also includes $\kappa_i$. We associate each historical query with its recorded verifier outcome, its position in the recent experience window, and whether it was originally processed by an earlier adapter. The available trajectory, diagnostic, and historical features are combined into a query-level representation; queries outside $\mathcal P_t$ contribute their recorded trajectories and outcomes without diagnostic features. An attention layer assigns weights to the $M$ query representations and aggregates them into the decision-point representation $h_t$ used for evolution advantage prediction.

\begin{algorithm}[t]
\caption{\textsc{Latch}: Selective Agent Evolution}
\label{alg:latch}
\begin{algorithmic}[1]
\Require Frozen backbone $\Theta$, initialized adapter $\phi_0$, development streams, online batches $\{\mathcal B_t\}_{t=1}^{T}$
\State Initialize a fixed continuation policy
\For{each predictor-training round}
    \For{each development decision point reached under the continuation policy with $H$ subsequent batches available}
        \State Construct trajectory and realizability evidence from the current experience
        \State Fork identical states; force \texttt{update} and \texttt{wait} as their first actions
        \State Continue both branches on the same next $H$ batches under the shared continuation policy, with paired random seeds
        \State Compute the paired target $A_{t,H}$ using Eq.~(\ref{eq:evolution-advantage})
    \EndFor
    \State Train $\operatorname{TrajEnc}_{\psi}$ and $\operatorname{MLP}_{\omega}$ on the paired targets
    \State Use the frozen predictor's update--wait rule as the next continuation policy
\EndFor
\State Freeze the final predictor; set $\phi\gets\phi_0$ and initialize online experience and replay memory
\For{$t=1,\ldots,T$}
    \State Answer and verify all queries in $\mathcal B_t$; record their experiences and maintain replay memory
    \If{$t<T$}
        \State Reevaluate diagnostic queries under $\phi$ to obtain $\delta_{i,0:N_S}$ and $\kappa_i$
        \State Compute $h_t$, local realizability, and cross-query consistency
        \State Predict $\widehat A_{t,H}$ using Eq.~(\ref{eq:predicted-evolution-advantage})
        \If{$\widehat A_{t,H}>0$}
            \State Update $\phi$ with OPSD using Eq.~(\ref{eq:opsd-objective})
        \EndIf
    \EndIf
\EndFor
\end{algorithmic}
\end{algorithm}

\section{Paired Evolution Advantage Estimation} \label{app:advantage-training}
We construct predictor training examples at decision points in development streams disjoint from the online evaluation streams. At each point, we compute the trajectory and realizability features from the experience available before the decision, then copy the same agent state, including the current adapter, experience history, and replay memory, into two rollout branches. The first branch is forced to update immediately with OPSD, while the second is forced to wait. Both branches receive the same subsequent experience batches over horizon $H$. After the first action, they follow the same continuation policy, which evaluates each branch's current state at later decision points. We use a fixed continuation policy in the initial round of label generation. In subsequent rounds, the predictor trained in the preceding round is frozen and used as the continuation policy for both branches; the resulting labels are used to train the next predictor.

We pair stochastic operations across the two branches by using the same random seed for each rollout replicate and the same seed at corresponding update opportunities. For each branch, we average the verifier outcomes within each future batch and compute the finite-horizon return in Eq.~(\ref{eq:evolution-advantage}). To measure retention, we select a fixed set of held-out, verified queries from the pre-online data, disjoint from the continuation batches. We evaluate this same set before branching and at the end of each rollout; its mean verifier outcome supplies the retention term in the return. The update-branch return minus the wait-branch return gives one paired estimate of $A_{t,H}$. When multiple replicates are used, their mean provides the regression target, and their variance records the uncertainty of that estimate.

The predictor receives only features computed before the branches diverge: $h_t$, local realizability, and cross-query consistency. We standardize the advantage targets using statistics from the predictor training split and fit the predictor with a Huber regression loss. When labels have multiple rollout replicates, estimates with greater replicate variance receive lower weight. Model selection uses held-out development streams, and the resulting predictor is frozen before online evaluation. During online evaluation, its predicted advantage $\widehat A_{t,H}$ determines the update--wait action.

\section{Detailed Experimental Settings}

\subsection{Dataset Descriptions} \label{app:datasets}
Our evaluation uses seven datasets spanning four task types: mathematical reasoning, code generation, general reasoning, and multi-hop question answering. The mathematical datasets range from grade-school word problems to competition-level questions across several subject areas. The code-generation datasets specify Python programming tasks and provide tests that exercise the required behavior. The remaining datasets include heterogeneous reasoning problems and questions whose answers depend on evidence distributed across multiple documents. We describe the content and distinguishing characteristics of each dataset below.

\textbf{GSM8K.} GSM8K~\citep{cobbe2021training} consists of grade-school mathematics word problems written by human annotators. It contains 7,473 training problems and 1,319 test problems. Each problem describes a situation in natural language, often involving several quantities and relationships that must be identified before a calculation can be performed. Although the required operations are elementary---primarily addition, subtraction, multiplication, and division---solving a problem typically involves multiple dependent steps. For example, an intermediate quantity may need to be calculated before it can be used to determine the final answer. Each example provides a worked solution that records the calculations and ends with a numerical answer. The dataset therefore combines comprehension of a word problem with the ability to maintain a consistent sequence of arithmetic operations.

\textbf{MATH.} MATH~\citep{hendrycks2measuring} contains 12,500 problems from high-school mathematics competitions, divided into 7,500 training and 5,000 test problems. It covers seven subject areas: prealgebra, algebra, intermediate algebra, geometry, number theory, counting and probability, and precalculus. Problems are also assigned difficulty levels from one to five. Each example includes a complete step-by-step solution and a final answer, commonly expressed as a mathematical expression rather than a single integer. Depending on the subject, a solution may involve manipulating equations, applying geometric properties, constructing a counting argument, or combining several mathematical results. The range of subjects and difficulty levels distinguishes MATH from arithmetic-focused word-problem datasets: the solver must identify an appropriate approach as well as carry out the subsequent derivation.

\textbf{HumanEval+.} HumanEval+ is the EvalPlus~\citep{liu2023your} extension of HumanEval~\citep{chen2021evaluating}. HumanEval contains 164 Python function-completion problems. A problem supplies the beginning of a function, including its signature and a docstring describing the desired behavior, and asks for an implementation of that function. The specifications cover varied operations on numbers, strings, lists, and other Python objects; a correct implementation must satisfy the behavior described by the docstring, including cases beyond any examples it contains. HumanEval includes reference implementations and unit tests for its problems. HumanEval+ keeps the underlying programming tasks but substantially expands the test suites, introducing many more inputs for each function. This expansion helps distinguish implementations that satisfy the general specification from those that happen to work on only a small set of familiar cases.

\textbf{MBPP+.} MBPP+ extends Mostly Basic Programming Problems (MBPP)~\citep{austin2021program} through EvalPlus~\citep{liu2023your}. The original MBPP dataset contains 974 short Python programming tasks intended to be accessible to entry-level programmers. Each task has a natural-language description and example test cases that illustrate the requested behavior. The problems involve basic program synthesis across a range of common operations, including numerical calculations, string processing, and manipulation of Python data structures. The examples clarify the intended input--output relationship but need not cover every case that a correct program should handle. MBPP+ builds on a manually curated subset of these tasks and adds a substantially larger collection of unit tests. As with HumanEval+, the expanded tests expose programs that reproduce the provided examples without correctly implementing the more general task description.

\textbf{BBH.} BIG-Bench Hard (BBH)~\citep{suzgun2023challenging} is a collection of 23 tasks selected from BIG-Bench. At the time of its construction, these tasks were among those on which evaluated language models had not surpassed average human-rater performance. BBH does not follow a single question template: its tasks include logical deduction, tracking shuffled objects, reasoning about dates, interpreting sequences of operations, and resolving ambiguities in language. The information needed to answer a question is generally contained in its prompt, but reaching the answer may require maintaining several intermediate states or applying multiple constraints in the correct order. Task formats also vary, with some questions requesting a choice from specified options and others requiring a short generated answer. This heterogeneity makes BBH a collection of distinct reasoning challenges rather than a benchmark centered on one domain or operation.

\textbf{HotpotQA.}
HotpotQA~\citep{yang2018hotpotqa} contains approximately 113,000 question--answer pairs constructed from Wikipedia articles. Its questions are designed to require information from multiple documents rather than a single passage. In a bridge question, information in one document identifies an intermediate entity that must be investigated in another document. In a comparison question, the answer depends on retrieving facts about two entities and determining how those facts relate. Each example provides an answer together with sentence-level supporting-fact annotations that identify the evidence required for the reasoning chain. HotpotQA offers a distractor setting, in which the relevant documents are mixed with unrelated documents, and a full-wiki setting, in which evidence must be located within the broader Wikipedia collection. Thus, the questions involve both identifying relevant evidence and combining it across documents.

\textbf{MuSiQue.} MuSiQue~\citep{trivedi2022musique} is a multi-hop question-answering dataset constructed by composing single-hop questions into connected reasoning chains. During construction, an answer obtained at one step becomes necessary for resolving another step; the final question is therefore intended to depend on the intervening information rather than on one isolated passage. MuSiQue-Ans contains approximately 25,000 answerable questions with two to four reasoning hops and several composition structures. Questions are accompanied by passages that contain the necessary evidence as well as distractor passages, requiring the solver to identify and connect the relevant information. The dataset also provides MuSiQue-Full, which adds unanswerable contrast questions created by withholding information needed at an intermediate step. These design choices target disconnected reasoning, in which a system reaches an answer without following the full chain of evidence.

\textbf{SWE-bench.} SWE-bench~\citep{ICLR2024_swebench} evaluates the ability of language-model agents to resolve real-world software engineering issues collected from open-source GitHub repositories. Each task provides an issue description and a repository at a specified commit, requiring the agent to inspect the codebase, identify the underlying problem, and implement appropriate modifications. Unlike conventional code-generation benchmarks that focus on isolated functions, SWE-bench requires repository-level understanding, navigation across multiple files, and coordinated code changes. Solutions are evaluated by executing task-specific tests that verify whether the generated patches resolve the reported issues without introducing regressions. We use SWE-bench Verified, a human-validated subset of 500 instances designed to improve task clarity, correctness, and evaluation reliability. This benchmark assesses agents' ability to integrate code understanding, iterative problem solving, and execution feedback in realistic software maintenance tasks.

\textbf{WebArena.} WebArena~\citep{ICLR2024_webarena} provides a realistic and reproducible environment for evaluating autonomous agents on interactive web tasks. It consists of fully functional websites spanning e-commerce, social forums, collaborative software development, and content management, supplemented by tools and external knowledge resources. Each task specifies a natural-language goal that the agent must accomplish through sequential browser interactions, such as navigating pages, retrieving information, completing forms, and modifying website content. These tasks often require multi-step planning and adaptation to intermediate observations, as individual actions may alter the environment and determine subsequent operations. Task completion is evaluated using programmatic functional correctness checks that verify whether the intended goal has been achieved. WebArena therefore measures the ability to translate high-level instructions into coordinated actions while maintaining consistency across extended interaction trajectories.

\textbf{AppWorld.} AppWorld~\citep{trivedi-etal-2024-appworld} evaluates interactive coding agents in a simulated digital environment comprising nine interconnected applications accessible through 457 APIs. The environment models everyday digital activities, including communication, information management, and application-based transactions, with persistent states and simulated user data. Tasks are specified through natural-language instructions and require agents to interact with multiple applications by generating and executing code that coordinates API calls, processes intermediate results, and modifies application states. Unlike conventional tool-use benchmarks centered on isolated API calls, AppWorld emphasizes complex control flow, multi-application coordination, and iterative interaction with a stateful environment. Task outcomes are assessed through programmatic state-based tests that verify the required changes while detecting unintended side effects. We evaluate on the Test-Normal split, which measures task completion under the standard evaluation setting.

Together, the seven datasets cover different sources of difficulty: translating natural-language descriptions into calculations or programs, selecting and combining mathematical techniques, maintaining intermediate states across varied reasoning tasks, and integrating evidence across documents. Their distinct problem formats and annotation structures provide a broad characterization of the tasks considered in this work.

\subsection{Comparison Baselines} \label{app:baselines}

We consider four controls for update timing and four methods for learning from agent experience. The timing controls vary when an adapter update is performed, while the experience-learning methods differ in how they extract, retain, and reuse information from past interactions. We describe each baseline below.

\begin{itemize}
\item \textsc{Vanilla} uses the initialized agent throughout the query stream without updating its reasoning adapter or adding an experience-learning mechanism. The agent processes each incoming query with the same policy, so completed tasks do not change its behavior on later queries. This baseline establishes the performance of the underlying backbone and its initial adapter in the absence of online evolution. It also provides a reference for the computational cost incurred by methods that adapt during the stream.

\item \textsc{Periodic} performs an adapter update at fixed intervals. Its decisions depend only on the position in the stream: once the interval is specified, the update points are determined in advance and do not depend on task outcomes or the content of recent experiences. The policy therefore distributes updates across the stream but cannot respond to changes in the potential value of adaptation. Comparing against \textsc{Periodic} tests whether selecting update times from accumulated experience is more useful than following a predetermined schedule.

\item \textsc{Always} performs an adapter update at every decision point, regardless of task outcomes or accumulated experience. Unlike selective update strategies, it applies the same OPSD update operator without evaluating whether the current experience warrants adaptation. This aggressive schedule maximizes update frequency but incurs additional training costs and may reinforce transient or unhelpful reasoning patterns. Comparing against \textsc{Always} tests whether selective evolution can achieve better performance and efficiency than indiscriminate updating.

\item \textsc{Random} selects update points at random, without using feedback or features of the accumulated experience to guide the selection. Unlike \textsc{Periodic}, its updates need not be evenly spaced, allowing the comparison to separate the effect of a regular schedule from that of making updates at arbitrary points. The resulting decisions may occur during both useful and unproductive periods of adaptation, providing a control for improvements attributable merely to performing updates.

\item \textsc{Early} concentrates adapter updates near the beginning of the stream and subsequently retains the resulting adapter. This schedule tests the assumption that adaptation is most valuable when the agent has encountered relatively few tasks and can use the learned changes throughout the remainder of the stream. Because its decisions are fixed in advance, it does not account for useful patterns or changes in task demands that emerge later.

\item \textsc{ACE}~\citep{zhang2026agentic} treats an agent's context as an evolving playbook of task-relevant strategies. Its workflow separates experience generation, reflection on successful and unsuccessful behavior, and curation of the resulting insights. Rather than repeatedly rewriting the entire playbook, ACE applies structured, incremental edits that retain useful details while controlling redundancy. The updated playbook is supplied as context for subsequent tasks. ACE thus provides a comparison with experience-driven adaptation through the agent's external context rather than its model parameters.

\item \textsc{ReMe}~\citep{cao2026remember} maintains a procedural memory containing reusable ``how-to'' knowledge derived from agent interactions. It distills experience through success-pattern extraction, failure analysis, and comparisons between outcomes. For a new task, it retrieves relevant memories using context-sensitive indexing; as more experience becomes available, utility-based refinement adds useful entries and removes outdated ones. This memory lifecycle goes beyond storing raw trajectories or accumulating an append-only collection of notes. ReMe provides a comparison with an agent that improves future decisions by refining and retrieving procedural knowledge.

\item \textsc{MaTTS}~\citep{ouyang2026reasoningbank} extends ReasoningBank, which distills reusable reasoning strategies from successful and failed agent trajectories. ReasoningBank retrieves relevant strategies to guide a new task and incorporates lessons from the resulting interaction into its memory. MaTTS allocates additional test-time computation to generate multiple trajectories or refinement steps for a task. It uses the resulting contrast between successful and unsuccessful explorations to construct more informative memory items, while the existing memory guides further exploration. This baseline combines experience-based memory evolution with increased test-time exploration rather than selecting when to update a reasoning adapter.

\item \textsc{EvolveR}~\citep{wu2026from} organizes agent improvement as a closed-loop experience lifecycle. An offline self-distillation stage converts interaction trajectories into a repository of abstract, reusable strategic principles. During online interaction, the agent retrieves relevant principles to guide its behavior and accumulates new trajectories. A policy reinforcement mechanism then uses interaction outcomes to iteratively improve the agent. EvolveR therefore provides a comparison with a method that couples explicit strategy distillation and retrieval with policy evolution, rather than deciding whether a particular batch of experience warrants an immediate adapter update.
\end{itemize}

\subsection{Metric Descriptions}
\label{app:metrics}

We report task performance using the metrics associated with each benchmark. All scores in the main results table are expressed as percentages, with higher values indicating better performance. Metrics are computed from the agent's response to each query and then aggregated over the corresponding benchmark.

\textbf{Exact Match for Mathematical Reasoning.}
For GSM8K and MATH, exact match (EM) measures whether the final answer extracted from a generated response matches the reference answer after benchmark-specific normalization. The intermediate explanation is not scored independently: a response receives credit only when its final answer is correct. For GSM8K, this comparison concerns the numerical answer to a word problem. MATH answers can also contain symbolic expressions, so answer extraction and normalization must preserve the mathematical content of the final expression. For a benchmark with $N$ problems, EM is the percentage of problems whose normalized predicted and reference answers match:
\begin{align}
\mathrm{EM}
&=
\frac{100}{N}
\sum_{i=1}^{N}
\mathbb{I}\!\left[
\operatorname{norm}(\hat{a}_i)
=
\operatorname{norm}(a_i)
\right].
\end{align}
where $\hat{a}_i$ and $a_i$ denote the extracted prediction and reference answer, respectively.

\textbf{Pass@1 for Code Generation.}
For HumanEval+ and MBPP+, we report Pass@1 using the expanded EvalPlus test suites. A generated program is counted as correct only if it executes successfully and passes all tests associated with its task, including the additional tests introduced by EvalPlus. A solution that passes the original tests but fails an added test is therefore counted as incorrect. With one generated candidate per task, Pass@1 is the percentage of tasks for which that candidate passes the complete test suite:
\begin{align}
\mathrm{Pass@1}
&=
\frac{100}{N}
\sum_{i=1}^{N}
\mathbb{I}\!\left[
\hat{c}_i\text{ passes all tests for task }i
\right].
\end{align}
where $\hat{c}_i$ is the generated program for task $i$. This execution-based measure evaluates program behavior rather than textual similarity to a reference implementation.

\textbf{Accuracy for BBH.}
For BBH, accuracy (Acc.) records whether the answer to each reasoning problem is correct. The generated response is reduced to the answer required by the corresponding task and compared with its reference answer; an incorrect answer receives no partial credit even if the response contains intermediate reasoning. Because BBH contains tasks with different output formats, answer extraction follows the format of each task. The reported accuracy aggregates these per-example correctness judgments over the evaluated BBH problems.

\textbf{Answer Exact Match for Multi-hop Question Answering.}
For HotpotQA and MuSiQue, answer EM measures whether the predicted answer matches a reference answer after text normalization. Unlike mathematical EM, this normalization operates on answer text, typically lowercasing it and removing punctuation, articles, and excess whitespace. The entire normalized answer must match for the example to receive credit. For MuSiQue examples with multiple accepted answer aliases, the prediction is compared against the available references and receives credit if it matches any of them. We report answer EM rather than exact match on supporting-fact annotations or reasoning traces.

\textbf{Token-level F1 for Multi-hop Question Answering.}
Token-level F1 measures partial overlap between a predicted answer and a reference answer. After text normalization, precision is the fraction of predicted tokens that occur in the reference, and recall is the fraction of reference tokens recovered by the prediction. Their harmonic mean gives the example-level score:
\begin{align}
P_i = \frac{|T(\hat{a}_i)\cap T(a_i)|}{|T(\hat{a}_i)|}, 
R_i= \frac{|T(\hat{a}_i)\cap T(a_i)|}{|T(a_i)|},
F_{1,i} = \frac{2P_iR_i}{P_i+R_i}.
\end{align}
where token overlap counts repeated tokens according to their frequencies. F1 is zero when the answers share no tokens; cases involving empty answers follow the benchmark scorer. When multiple reference answers or aliases are available, the highest score is used. The reported F1 is the mean of the example-level scores, multiplied by 100. Together, answer EM and F1 distinguish fully correct answers from answers that recover only part of the reference text.

\textbf{Scoring in the Online Stream.}
Each query is scored using the response produced by the agent's policy at the time that query is encountered. The response and its outcome are recorded before the outcome is added to the experience history or used in a subsequent update decision. An update made after a batch can affect future responses, but it does not change the scores already assigned to completed queries. The reported task metrics therefore aggregate responses produced during the online stream rather than reevaluating earlier queries with the final adapted policy.

\subsection{Stream Construction} \label{app:stream_construction}
We construct a separate online experience stream for each benchmark. Stream construction consists of three stages: organizing examples by dataset-specific attributes, forming batches within each group, and interleaving the resulting batches. 

For GSM8K, we include all 1,319 questions in the test split. We characterize each question using the number of annotated arithmetic operations and the length of its reference solution. Because these quantities have different scales, we rank questions separately by each quantity and combine the two normalized ranks into a difficulty score. Questions with similar scores are placed in the same difficulty group. The operation count captures the amount of explicit calculation, while solution length provides a complementary indication of the reasoning needed to reach the answer. For MATH, we use the dataset's provided difficulty levels directly as groups, without deriving new labels from model predictions. For BBH, each task category forms a group, preserving the distinction among its different types of reasoning problems. HotpotQA questions are grouped by their annotated type, bridge or comparison. MuSiQue questions are grouped by the number of reasoning hops required to reach the answer. These attributes describe the structure of the questions and are used only to organize the stream. HumanEval+ and MBPP+ are handled differently: because we do not assign their programming problems difficulty groups, we generate a seeded random permutation for each dataset and form batches directly from that permutation.

Within each group, we shuffle the examples using a fixed random seed and divide the shuffled sequence into consecutive experience batches. A batch therefore contains examples from one group. For benchmarks with multiple groups, we cycle through groups with remaining batches and take one batch from each group per cycle. Once a group is exhausted, subsequent cycles continue over the remaining groups. This interleaving prevents the stream from presenting all examples of one type in a single uninterrupted segment and allows previously encountered types to recur later. The code-generation streams require no interleaving because they are formed from a single random permutation.

The resulting batch contents, batch boundaries, and batch order are identical for all methods evaluated on a benchmark with the same seed. Each query appears exactly once. The agent processes every query in a batch with the policy available at the start of that batch and does not update during batch execution. After the batch is complete, its responses are scored and the corresponding trajectories and feedback become available as experience. Every boundary after a nonterminal batch is then an update--wait decision point for the update-timing methods. An update can affect responses to later batches, whereas a wait decision retains the current adapter. For a stream containing $T$ batches, this yields $T-1$ decision opportunities.

Dataset annotations used for grouping, including GSM8K reference-solution properties, are not supplied as inputs to the evolution policy. At each decision point, the policy has access only to the completed experience and feedback available up to that boundary; future queries and their outcomes remain unavailable. Reference solutions used to organize the stream are not used as answers or adaptation targets before their associated queries have been processed.

\subsection{Details of the Ablation Study} \label{app:ablation_details}
We evaluate four ablations of \textsc{Latch} to examine the contributions of deep-to-shallow correction evidence, shared parameter realizability, evolution-advantage prediction, and latent-state distillation. The full model includes all four components. All variants use the same backbone, initial adapter, benchmark stream, diagnostic-query budget, and OPSD optimization settings unless the ablated component requires a change. Predictors whose inputs or update operators differ from those of the full model are trained on the corresponding development streams.

\begin{itemize}
\item \textit{Without Correction.}
We remove the correction profile $\{\delta_{i,n}\}_{n=0}^{N_S}$ and output-distribution discrepancy $\kappa_i$ from the query representations used to construct $h_t$. The trajectory encoder therefore represents recorded shallow reasoning trajectories and verifier outcomes without these direct correction features. The deep and shallow diagnostic paths remain available for computing the realizability and consistency scores, and the deep teacher remains available for OPSD. We retrain the advantage predictor using the reduced trajectory representation.

\item \textit{Without Realizability.}
We remove the local realizability score $E_{\mathcal A}(0)-E_{\mathcal A}(u_t^\star)$ and cross-query consistency score $E_{\mathcal C}(0)-E_{\mathcal C}(u_t^\star)$ from the advantage predictor. Its input consists only of the trajectory representation $h_t$, which still includes the deep-to-shallow correction evidence. The local subspace fitting procedure is omitted at decision time. We retrain the predictor on paired update--wait rollouts using this reduced input.

\item \textit{Without Advantage.}
We replace the learned finite-horizon advantage predictor with a decision rule based on the realizability diagnostics. At each decision point, we compute
\begin{align}
s_t
&=
\bigl[E_{\mathcal A}(0)-E_{\mathcal A}(u_t^\star)\bigr]
+
\bigl[E_{\mathcal C}(0)-E_{\mathcal C}(u_t^\star)\bigr].
\end{align}
OPSD is triggered when $s_t$ exceeds a threshold calibrated on development streams. This variant retains the diagnostic paths, local subspace analysis, and OPSD update operator, but does not use paired finite-horizon rollouts to train an update--wait predictor.

\item \textit{Without Latent KD.} We remove the terminal latent-state alignment term from OPSD by setting $\alpha=0$. The update objective becomes
\begin{align}
\mathcal L_{\mathrm{OPSD}}^{-\mathrm{lat}}(\phi)
&=
\mathcal L_{\mathrm b}(\phi)
+
\beta\mathcal L_{\mathrm r}(\phi).
\end{align}
Behavioral distillation from the frozen deep teacher, on-policy resampling of student completions, and replay retention remain unchanged. We generate paired development rollouts using this ablated update operator and train its advantage predictor on the resulting update--wait targets.
\end{itemize}

\section{Additional Experimental Results}

\subsection{Ablation Studies}

\begin{figure*}[t]
\centerline{\includegraphics[width=1.0\textwidth, trim=0 0 0 0,clip]{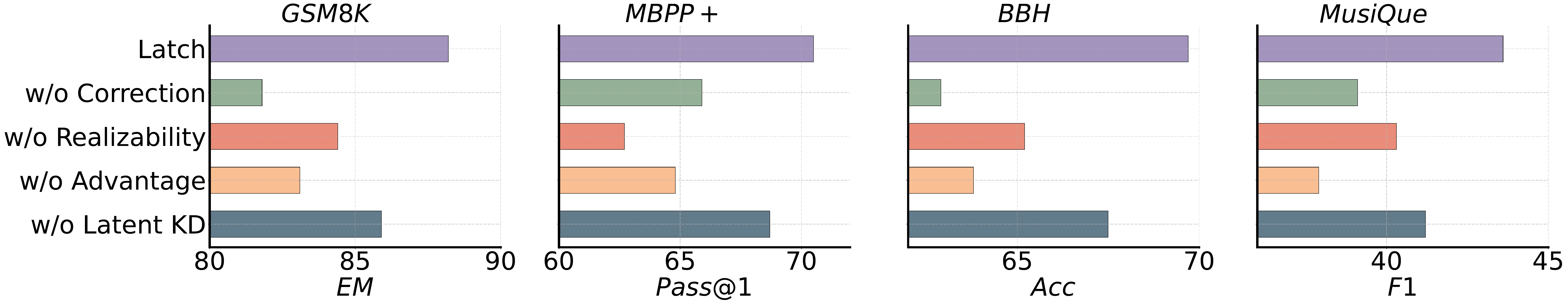}}
\caption{Ablation study across different representative reasoning tasks on LLaMA-3.1-8B.}
\label{ablation_appendix}
\end{figure*}

Figure~\ref{ablation_appendix} reports additional ablation results on GSM8K, MBPP+, BBH, and MuSiQue with LLaMA-3.1-8B. The full \textsc{Latch} model consistently outperforms all ablated variants, while the relative impact of each component varies across tasks. Removing deep-to-shallow correction produces the largest degradation on GSM8K and BBH, indicating the value of additional latent reasoning for identifying reusable corrections. This result suggests that historical trajectories and observed outcomes alone provide incomplete evidence about what the agent could gain from adaptation. Removing realizability analysis has the greatest impact on MBPP+, highlighting the importance of assessing whether query-specific corrections can be jointly internalized through a shared parameter update. The observed decline supports distinguishing corrections revealed by deeper reasoning from those that the reasoning adapter can effectively realize. On MuSiQue, removing advantage prediction causes the largest decline, supporting the role of future performance and capability retention in selecting update opportunities. This finding emphasizes the importance of evaluating the anticipated consequences of adaptation alongside the correction evidence available at the current decision point. Removing latent distillation also reduces performance across all four benchmarks, showing that terminal-state alignment contributes beyond behavioral distillation and replay. Although this ablation retains more performance than the other variants, its consistent deficit supports explicitly transferring deeper latent representations into the shallow policy. Together, these results support the complementary roles of correction discovery, realizability analysis, advantage prediction, and latent distillation in determining when to evolve and how to realize the selected updates.

\begin{figure*}[ht]
\centering
\subfloat[LLaMA-3.1-8B]{
    \includegraphics[width=0.5\textwidth, trim= 5 5 5 5,clip]{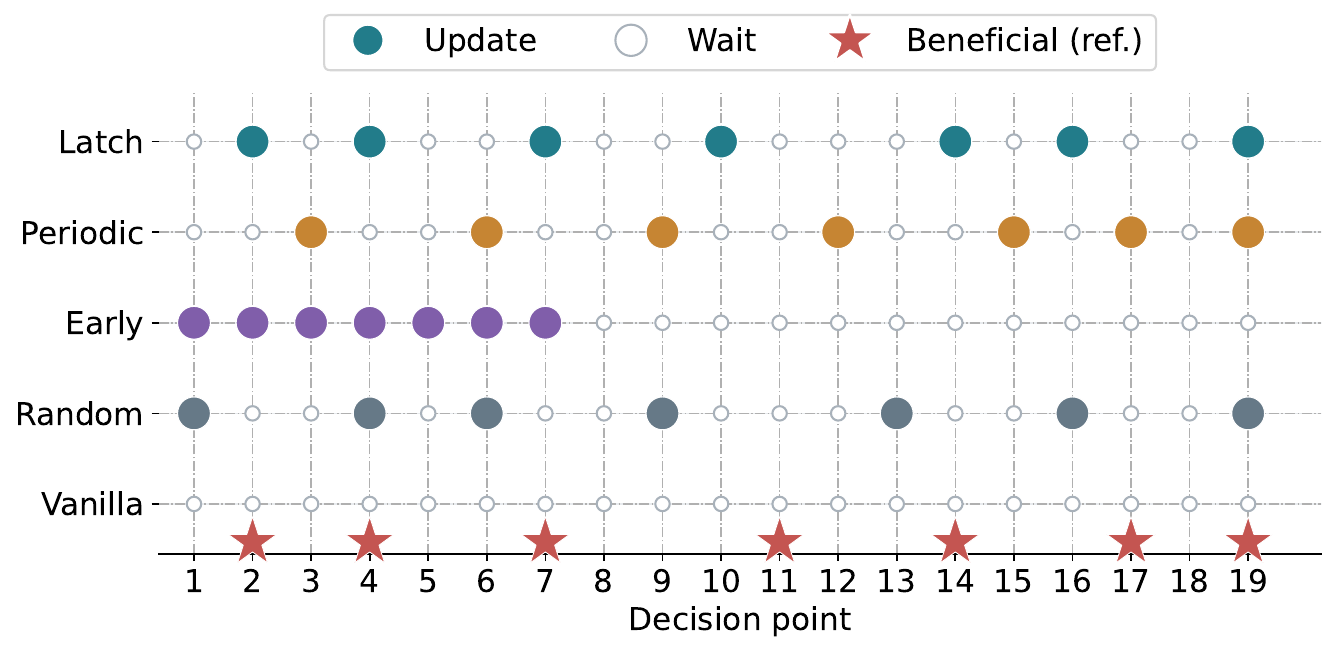}}
\subfloat[Qwen3.8-27B]{
    \includegraphics[width=0.5\textwidth, trim=5 5 5 5,clip]{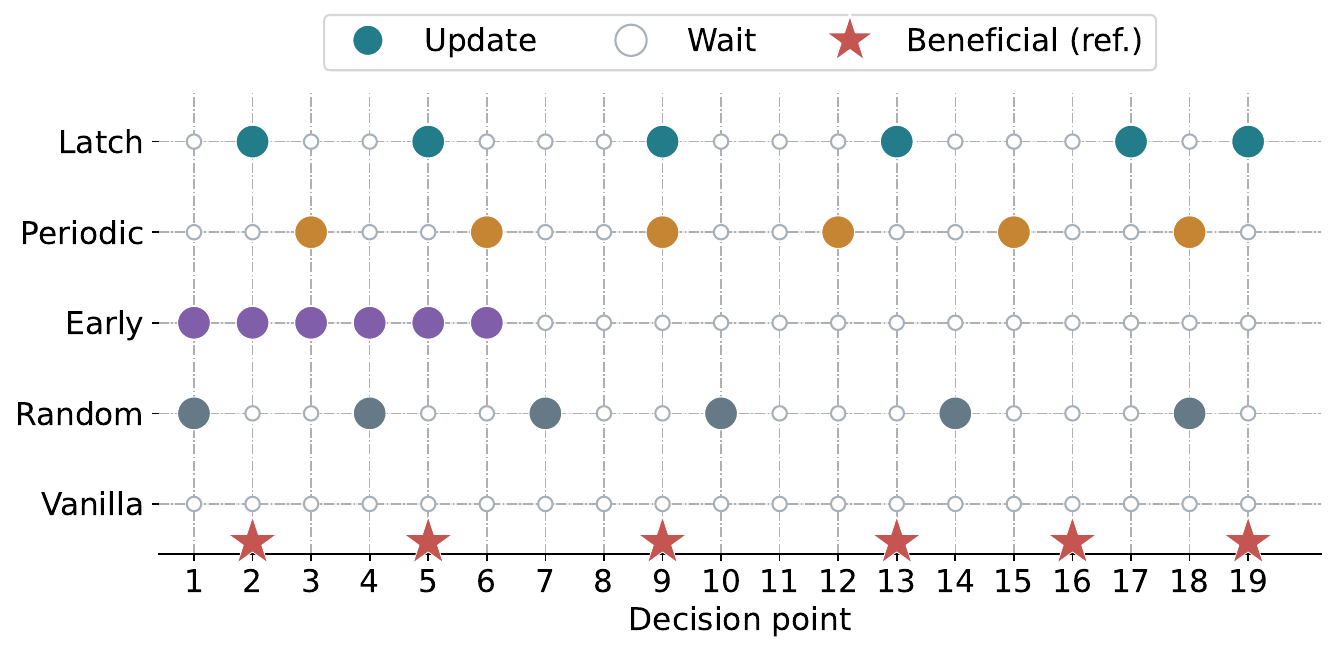}}
\caption{Evolution timing on MATH with different backbones.} 
\label{evolution_timing_math}
\end{figure*}

\begin{figure*}[ht]
\centering
\subfloat[LLaMA-3.1-8B]{
    \includegraphics[width=0.5\textwidth, trim= 5 5 5 5,clip]{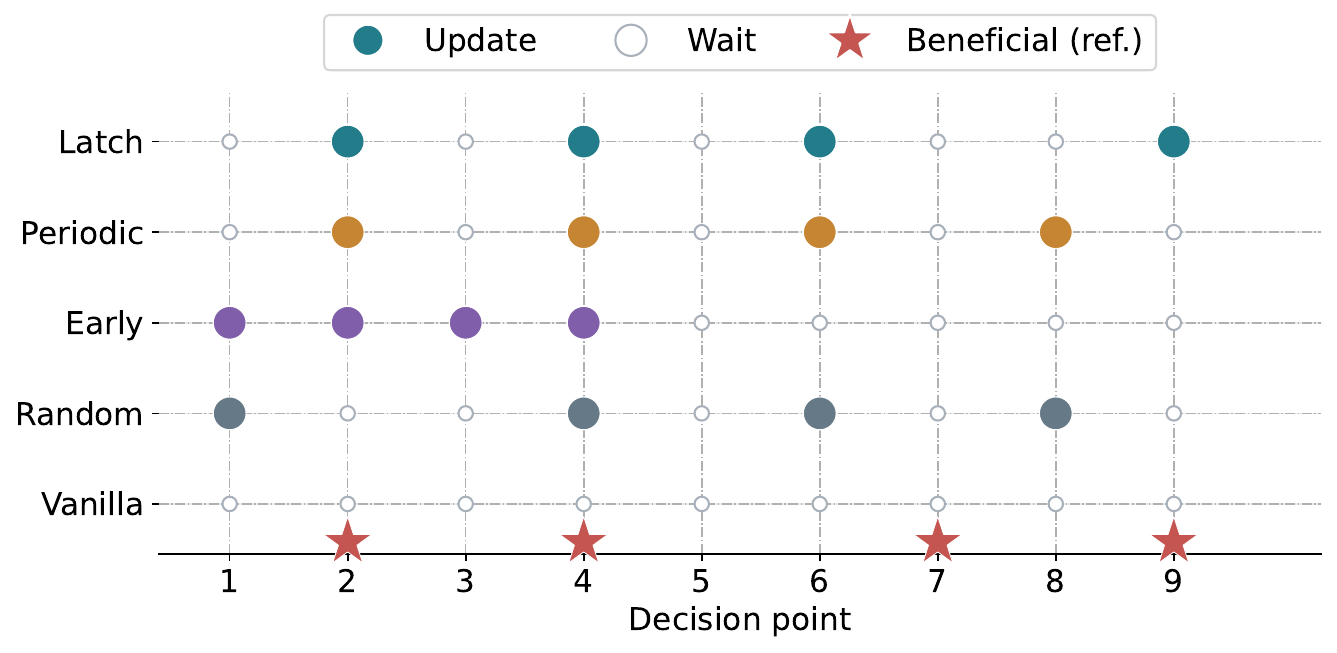}}
\subfloat[Qwen3.8-27B]{
    \includegraphics[width=0.5\textwidth, trim=5 5 5 5,clip]{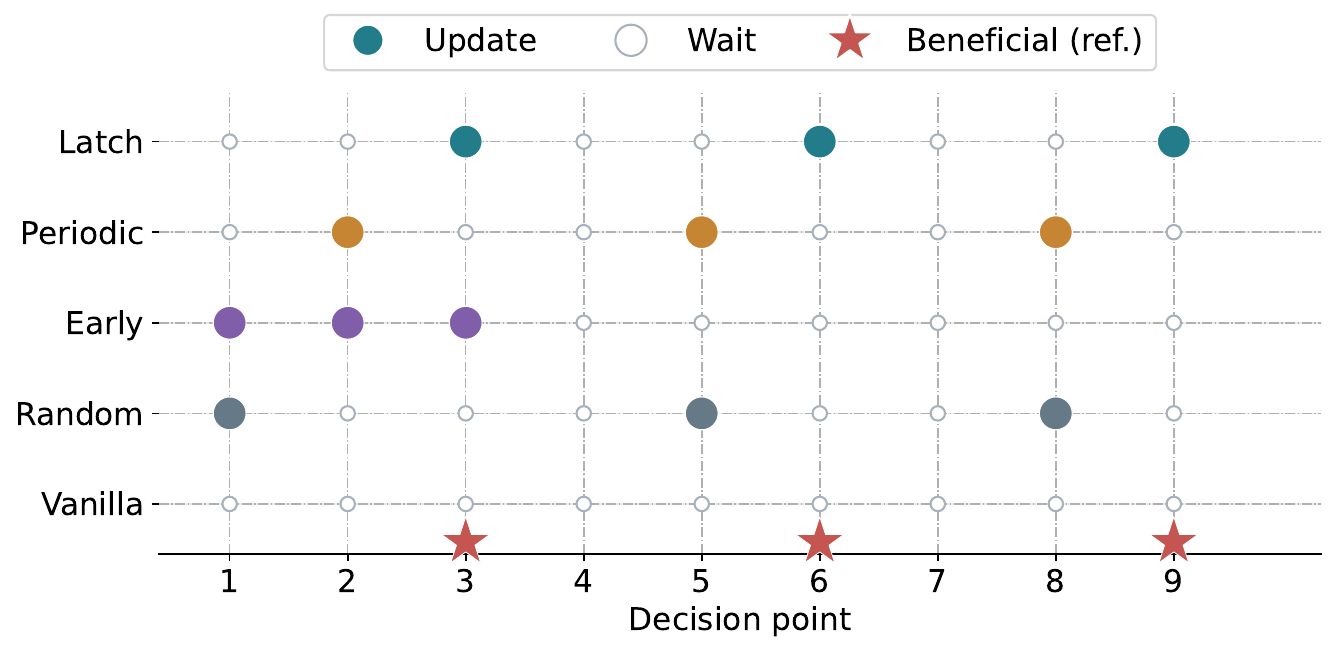}}
\caption{Evolution timing on HumanEval+ with different backbones.} 
\label{evolution_timing_humaneval}
\end{figure*}

\begin{figure*}[ht]
\centering
\subfloat[LLaMA-3.1-8B]{
    \includegraphics[width=0.5\textwidth, trim= 5 5 5 5,clip]{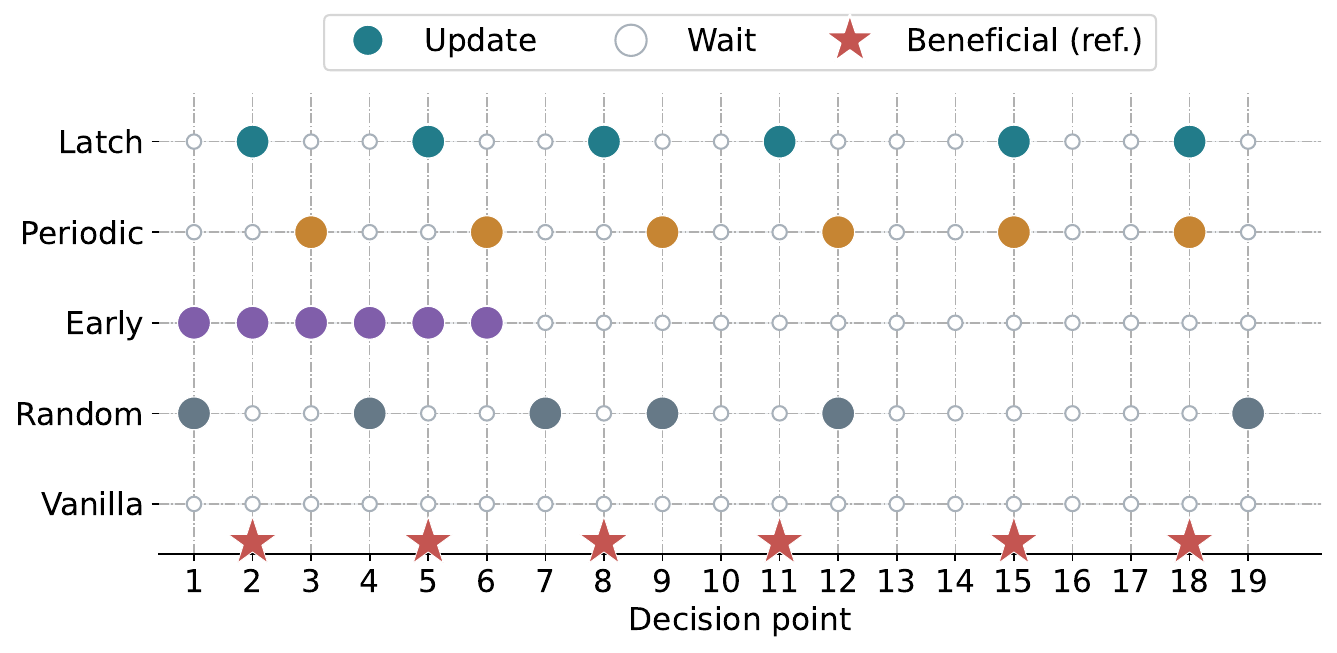}}
\subfloat[Qwen3.8-27B]{
    \includegraphics[width=0.5\textwidth, trim=5 5 5 5,clip]{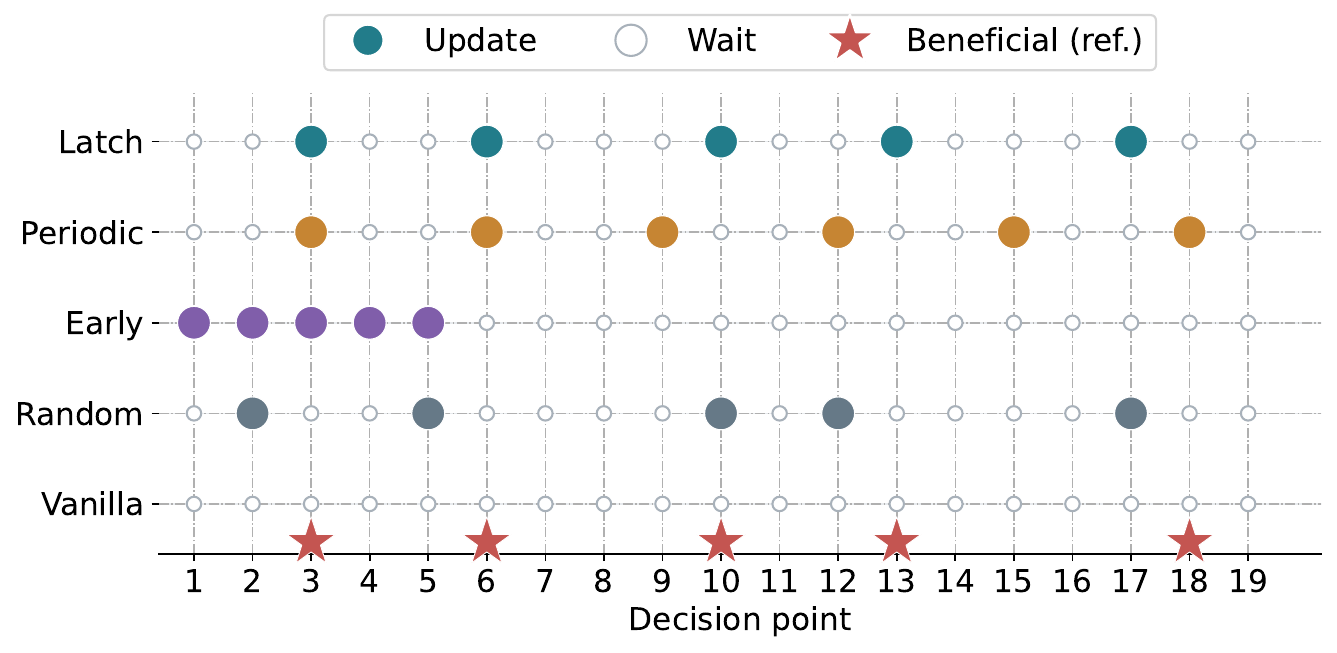}}
\caption{Evolution timing on MBPP+ with different backbones.} 
\label{evolution_timing_mbpp}
\end{figure*}

\begin{figure*}[ht]
\centering
\subfloat[LLaMA-3.1-8B]{
    \includegraphics[width=1.0\textwidth, trim= 5 5 5 5,clip]{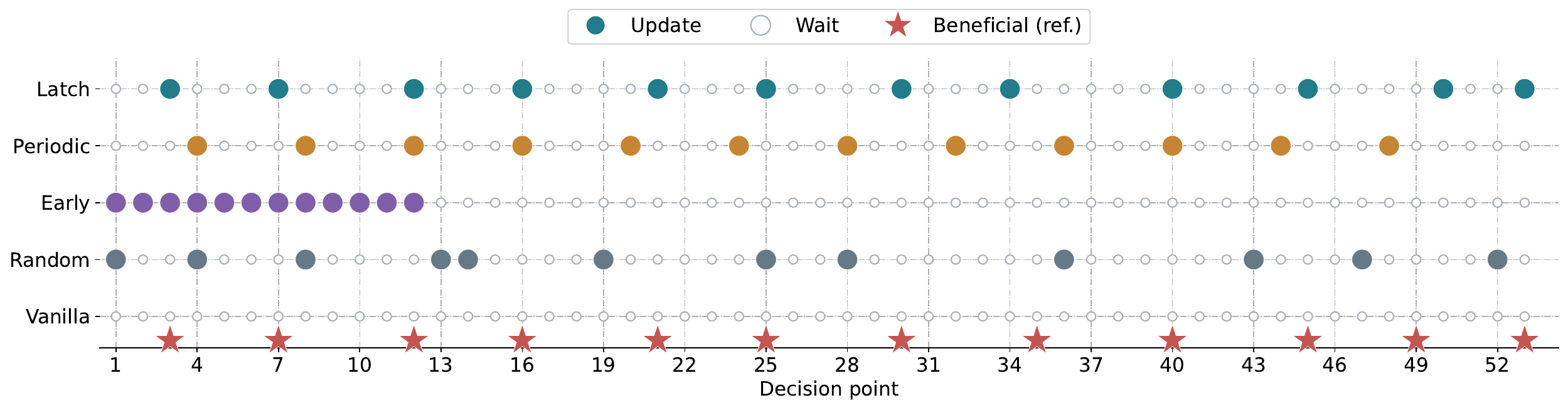}}
\hspace{2pt}
\subfloat[Qwen3.8-27B]{
    \includegraphics[width=1.0\textwidth, trim=5 5 5 5,clip]{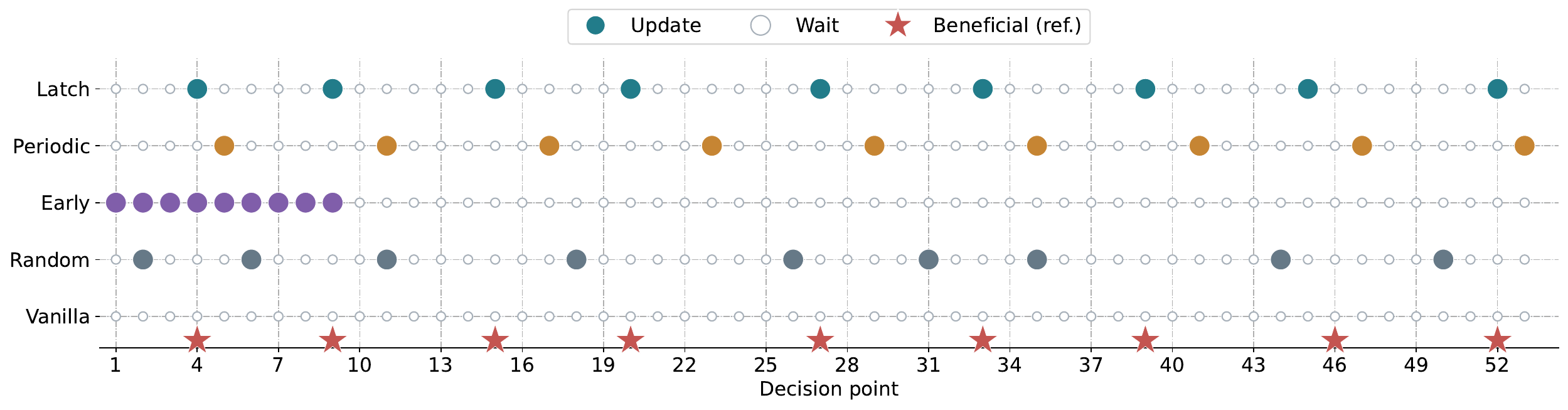}}
\caption{Evolution timing on BBH with different backbones.} 
\label{evolution_timing_bbh}
\end{figure*}

\subsection{Additional Evolution Timing Analysis}

\begin{figure*}[ht]
\centering
\subfloat[LLaMA-3.1-8B]{
    \includegraphics[width=0.5\textwidth, trim= 5 5 5 5,clip]{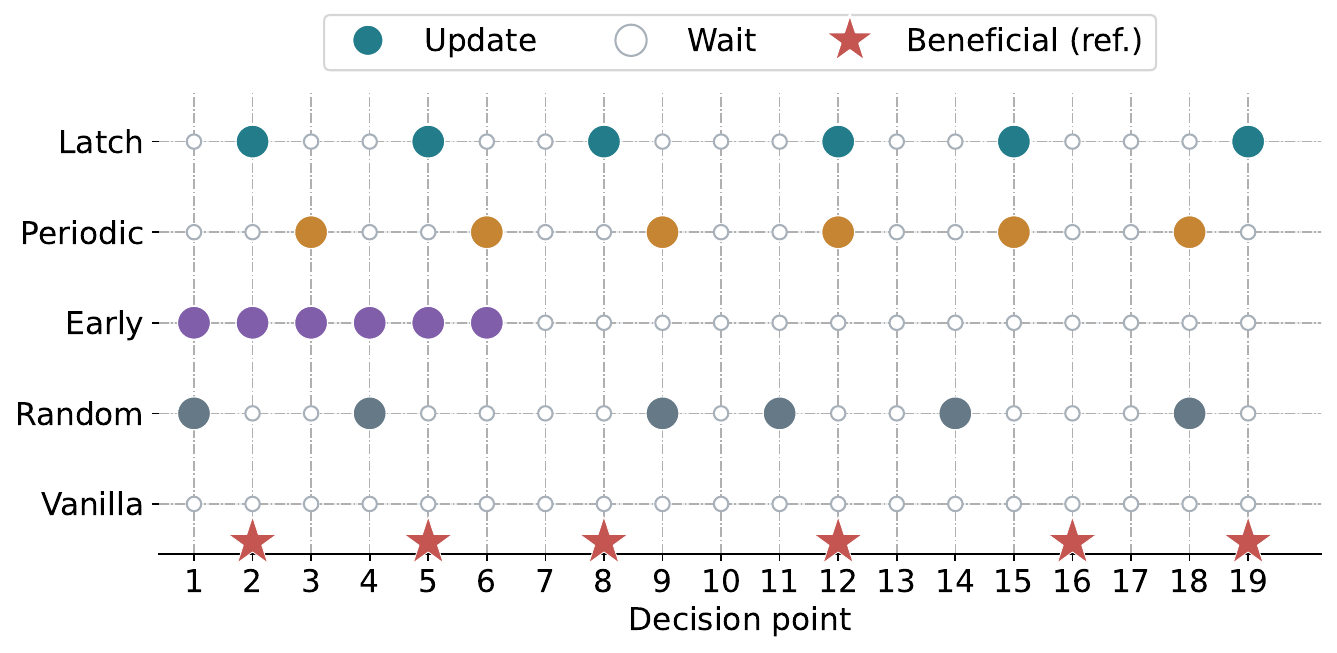}}
\subfloat[Qwen3.8-27B]{
    \includegraphics[width=0.5\textwidth, trim=5 5 5 5,clip]{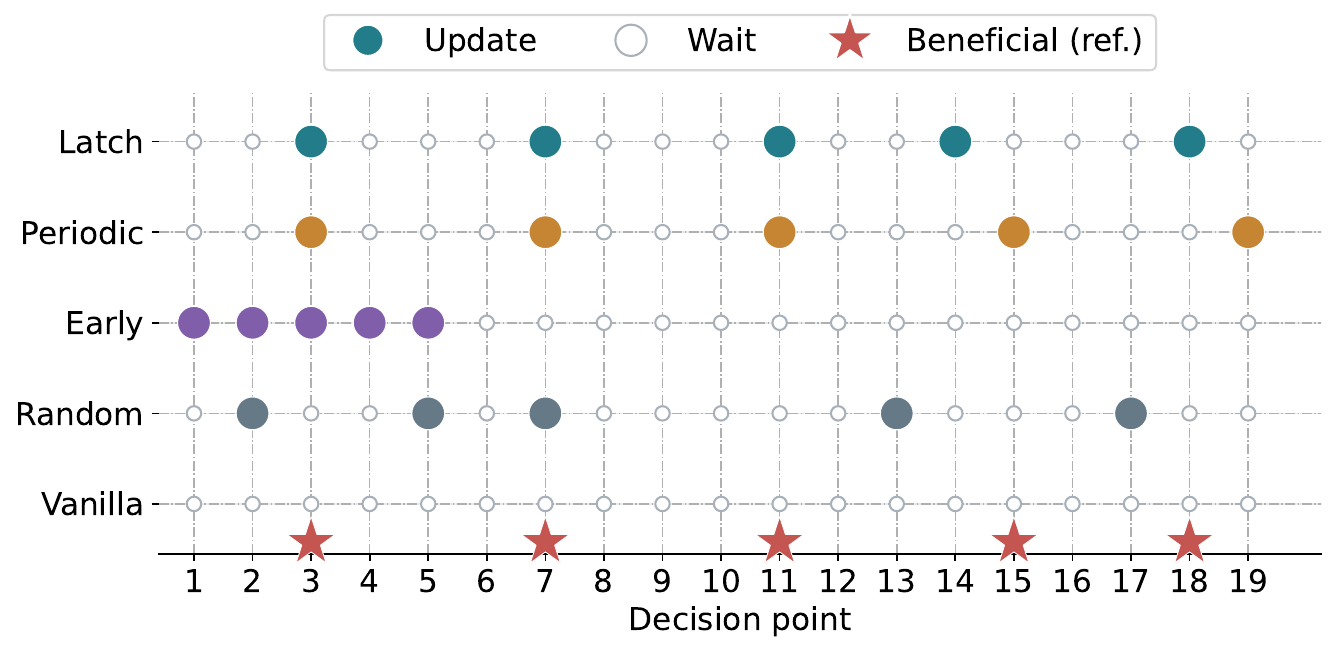}}
\caption{Evolution timing on HotpotQA with different backbones.} 
\label{evolution_timing_hotpotqa}
\end{figure*}

\begin{figure*}[ht]
\centering
\subfloat[LLaMA-3.1-8B]{
    \includegraphics[width=0.5\textwidth, trim= 5 5 5 5,clip]{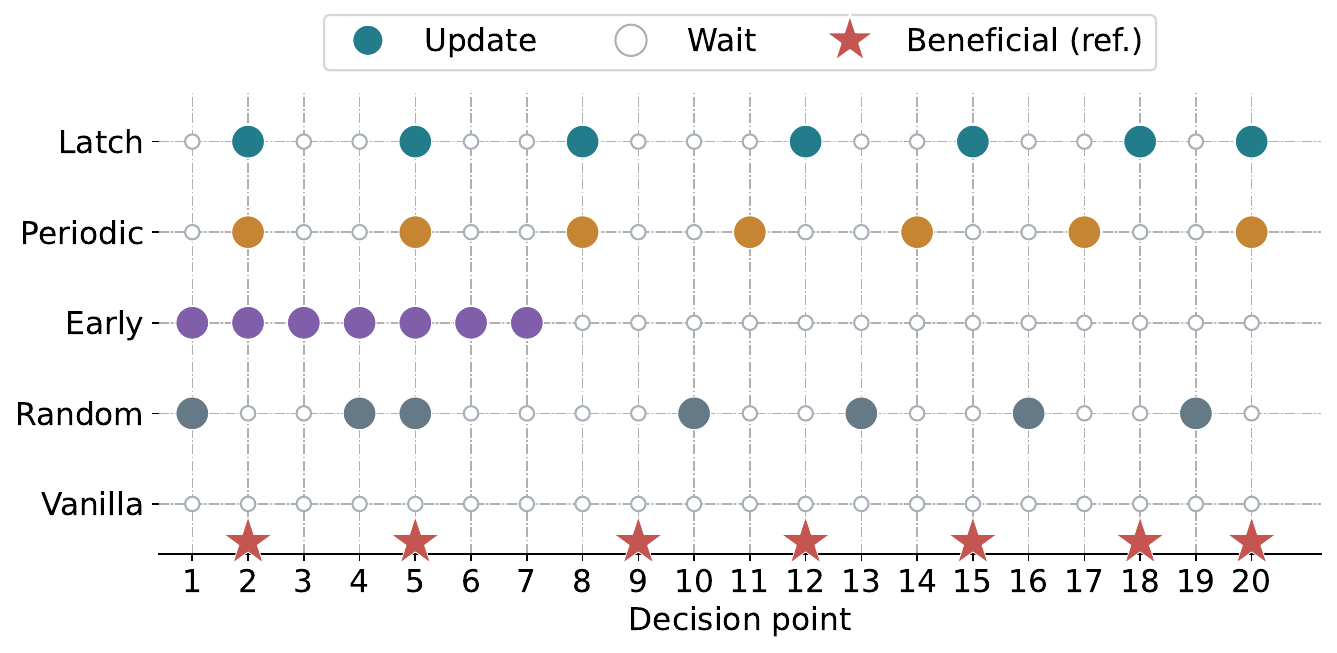}}
\subfloat[Qwen3.8-27B]{
    \includegraphics[width=0.5\textwidth, trim=5 5 5 5,clip]{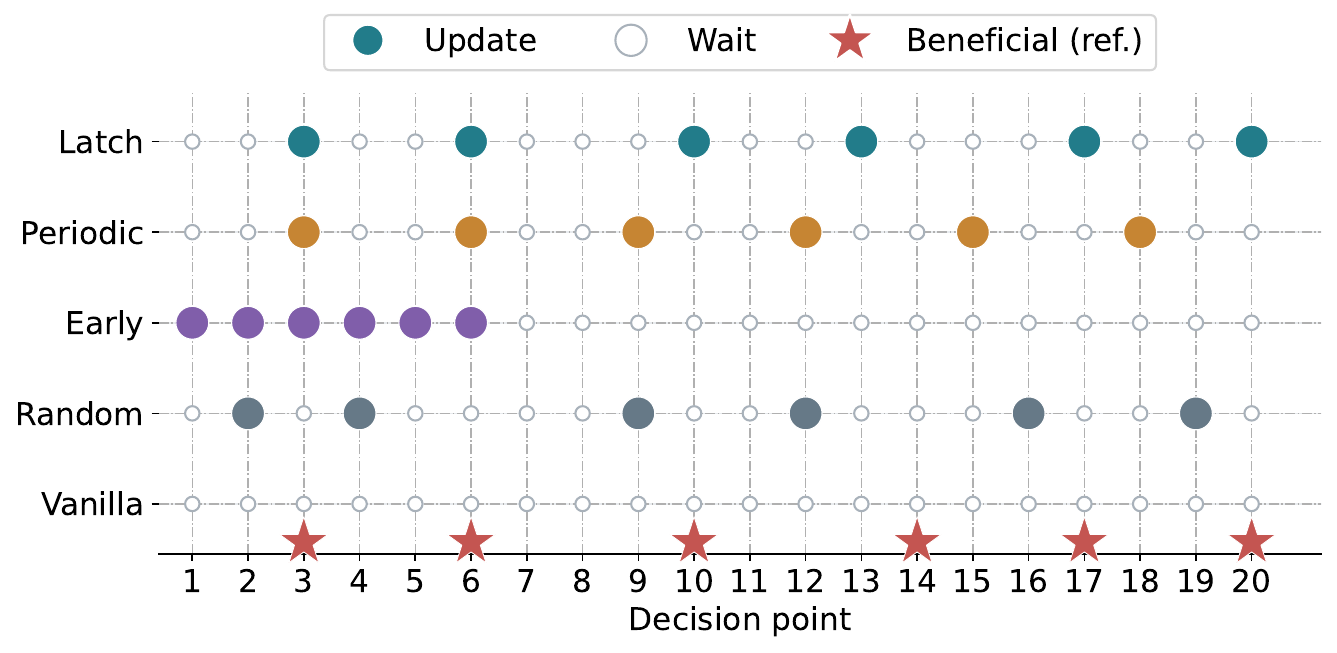}}
\caption{Evolution timing on MuSiQue with different backbones.} 
\label{evolution_timing_musique}
\end{figure*}

Figures~\ref{evolution_timing_math}--\ref{evolution_timing_musique} extend the evolution-timing analysis to MATH, HumanEval+, MBPP+, BBH, HotpotQA, and MuSiQue under both backbones. Red stars identify decision points with positive paired advantage along the fixed reference trajectory for each backbone. These markers provide a common reference for comparing the update schedules within each panel. Across the six benchmarks, \textsc{Latch} generally exhibits closer alignment with the marked points than the predefined timing policies, while distributing its updates across different stages of the stream.

The code-generation benchmarks illustrate this distinction at matched update counts. On MBPP+ with LLaMA-3.1-8B, \textsc{Latch} and \textsc{Periodic} each perform six updates, but all six \textsc{Latch} updates coincide with marked points, compared with two periodic updates. On HumanEval+ with Qwen3.8-27B, \textsc{Latch} selects all three marked points, whereas the three periodic updates fall between them. Thus, the difference in reference alignment arises from the selected positions even when the number of updates is identical. The HumanEval+ result with LLaMA-3.1-8B also shows that this alignment is not uniformly exact: \textsc{Latch} updates at point 6, while the corresponding marked opportunity occurs at point 7.

\begin{figure*}[ht]
\centering
\subfloat{
    \includegraphics[width=0.25\textwidth, trim= 5 5 5 5,clip]{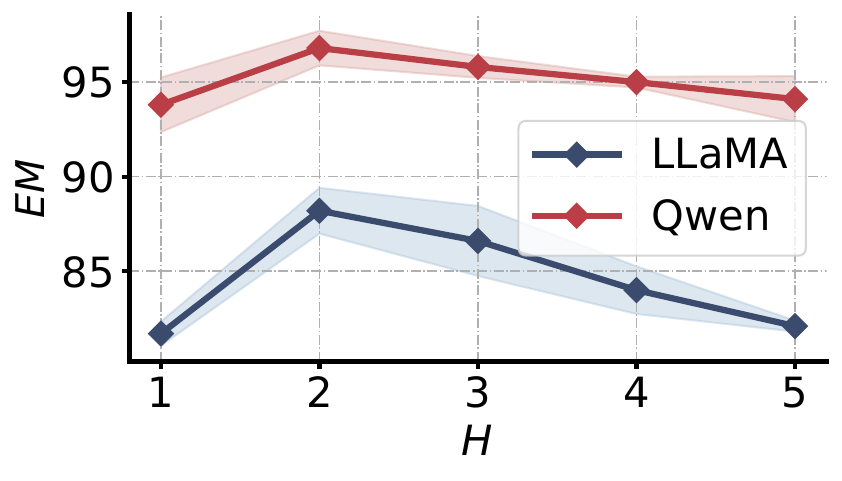}}
\subfloat{
    \includegraphics[width=0.25\textwidth, trim=5 5 5 5,clip]{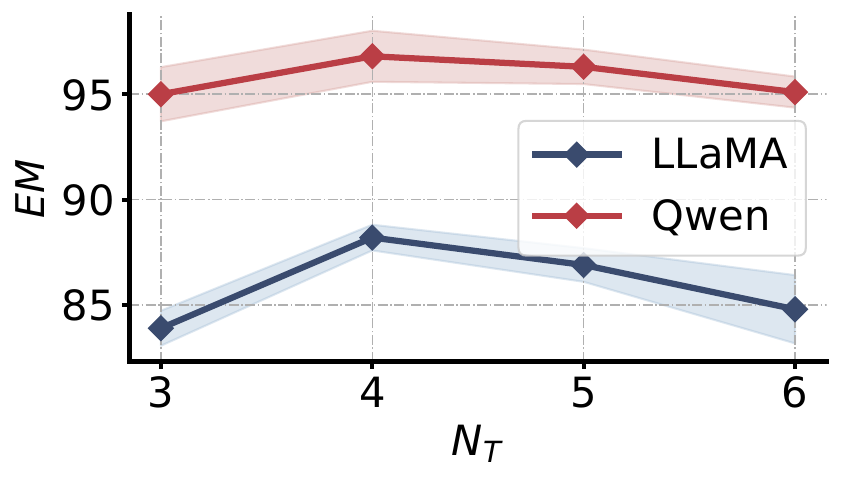}}
\subfloat{
    \includegraphics[width=0.25\textwidth, trim= 5 5 5 5,clip]{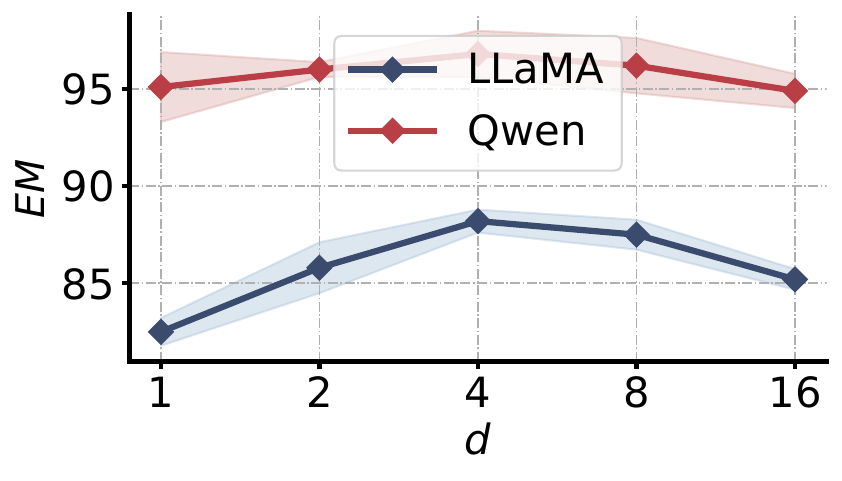}}
\subfloat{
    \includegraphics[width=0.25\textwidth, trim=5 5 5 5,clip]{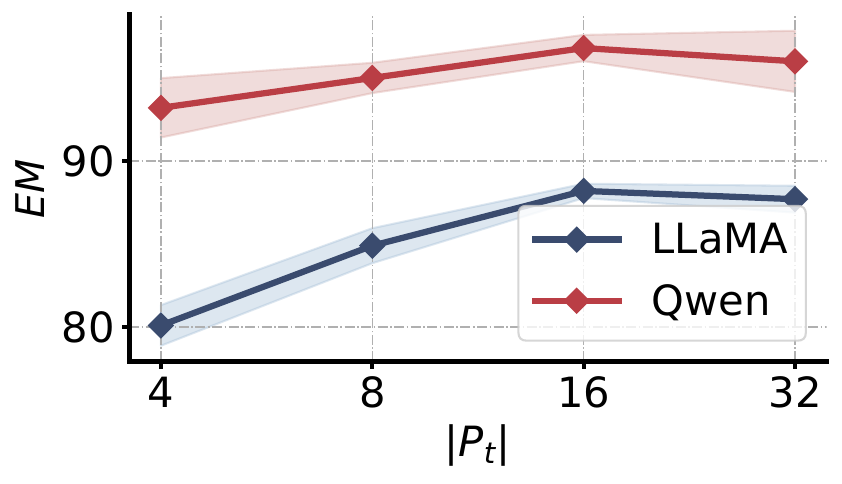}}
\caption{Hyperparameter analysis on GSM8K under various backbones.} 
\label{hyper_gsm8k}
\end{figure*}

\begin{figure*}[ht]
\centering
\subfloat{
    \includegraphics[width=0.25\textwidth, trim= 5 5 5 5,clip]{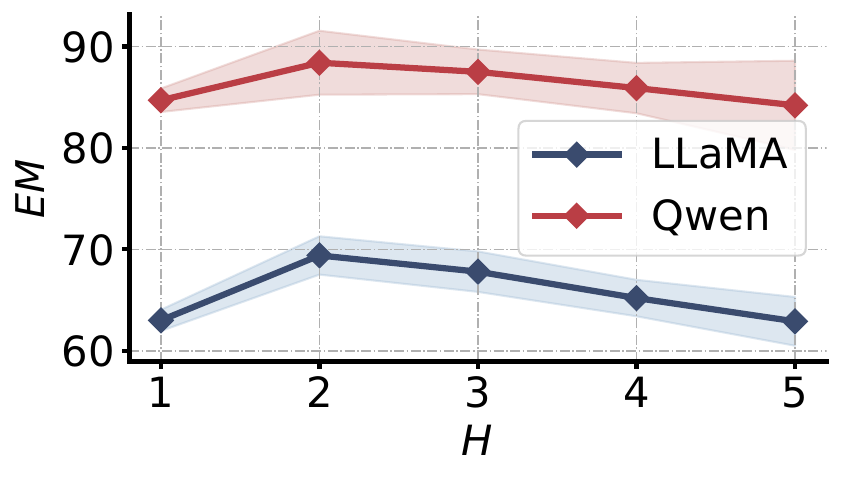}}
\subfloat{
    \includegraphics[width=0.25\textwidth, trim=5 5 5 5,clip]{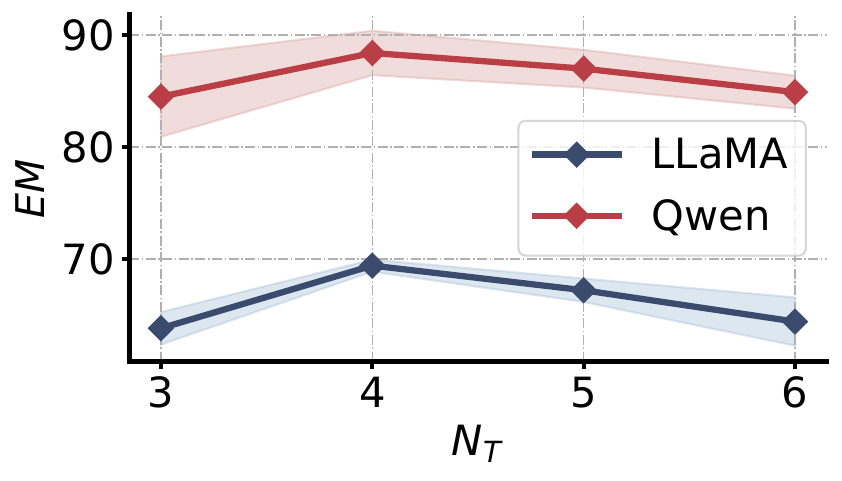}}
\subfloat{
    \includegraphics[width=0.25\textwidth, trim= 5 5 5 5,clip]{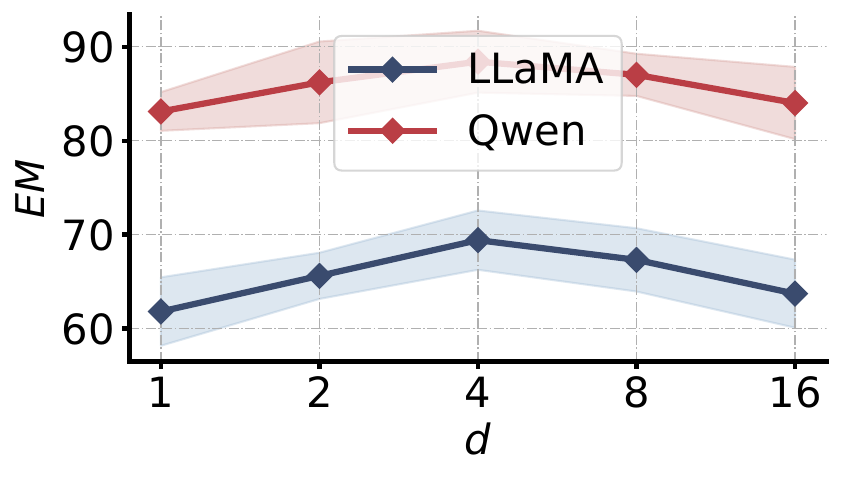}}
\subfloat{
    \includegraphics[width=0.25\textwidth, trim=5 5 5 5,clip]{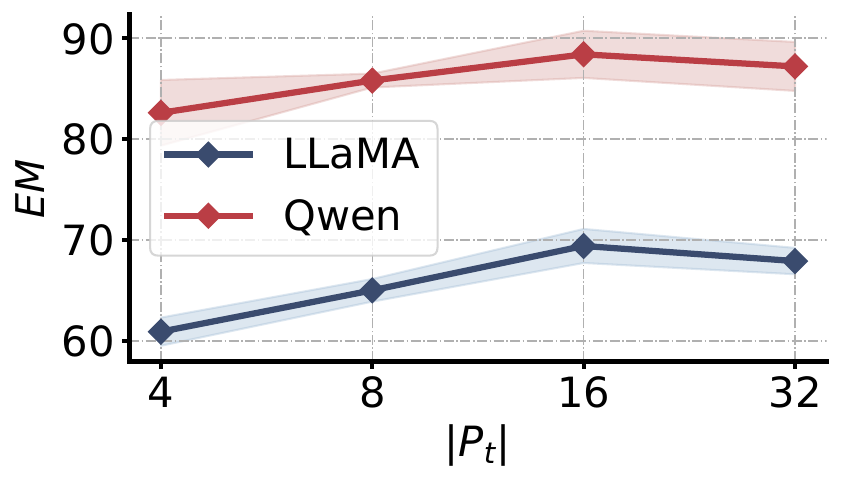}}
\caption{Hyperparameter analysis on HumanEval+ under various backbones.} 
\label{hyper_humaneval}
\end{figure*}

On MATH, \textsc{Latch} selects updates throughout the stream and captures several marked opportunities beyond the initial batches. With LLaMA-3.1-8B, five of its seven updates coincide with reference markers; with Qwen3.8-27B, five of its six updates coincide. In comparison, \textsc{Early} allocates its updates entirely to the beginning of the stream, leaving subsequent marked opportunities unused. The periodic schedule covers a broader temporal range, but its fixed spacing often places updates away from the reference markers.

The longer BBH streams make these scheduling differences more apparent. \textsc{Latch} continues to select updates across early, middle, and late stages, maintaining substantial overlap with the reference points over the extended sequence. \textsc{Early} exhausts its updates near the beginning, while the periodic and random schedules show less consistent alignment with the marked opportunities. The BBH results therefore complement the shorter streams by showing that the reference alignment of \textsc{Latch} persists across a larger number of decision points.

The multi-hop question-answering benchmarks exhibit a similar pattern. On HotpotQA, five of the six \textsc{Latch} updates with LLaMA-3.1-8B and four of the five updates with Qwen3.8-27B coincide with reference markers. On MuSiQue, the corresponding counts are six of seven and five of six. The remaining differences are localized: for example, \textsc{Latch} updates at point 8 rather than the marked point 9 on MuSiQue with LLaMA-3.1-8B, and at point 13 rather than point 14 with Qwen3.8-27B. Across both datasets, the selected schedules nevertheless capture marked opportunities at multiple stages of the stream.

Finally, the schedules vary across backbones. In the displayed streams, \textsc{Latch} performs fewer updates with Qwen3.8-27B than with LLaMA-3.1-8B on all six benchmarks. The selected positions also change: on HumanEval+, for instance, the schedule shifts from points $\{2,4,6,9\}$ to $\{3,6,9\}$. These differences illustrate that the learned evolution policy produces schedules specific to the current agent, adapting both update frequency and placement to its decision-point evidence.

\subsection{Additional Hyperparameter Sensitivity Analysis}

Figures~\ref{hyper_gsm8k} and~\ref{hyper_humaneval} report additional sensitivity results on GSM8K and HumanEval+ under both backbones. Across the tested configurations, both benchmarks favor $H=2$, $N_T=4$, $d=4$, and $|\mathcal P_t|=16$, consistent with the settings used in our main experiments.

Increasing the prediction horizon from $H=1$ to $H=2$ improves performance on both benchmarks, while longer horizons progressively reduce it. This pattern suggests that the immediate next batch provides an incomplete view of an update's value, whereas a moderate horizon captures useful downstream effects. The decline at larger $H$ is consistent with the greater difficulty of predicting outcomes across additional changes in the stream. LLaMA exhibits a larger variation across horizons, particularly on GSM8K, indicating greater sensitivity to this choice than Qwen in the evaluated settings.

For the deep reasoning path, increasing $N_T$ from $3$ to $4$ improves performance, but further increases provide no additional benefit. The peak at $N_T=4$ suggests that additional latent reasoning supplies useful correction signals up to a moderate depth. Beyond that point, deeper targets may become harder for the fixed shallow path to approximate and internalize. The similar trend on mathematical reasoning and code generation supports selecting the deep-path length according to the usefulness of its corrections rather than reasoning depth alone.

The subspace dimension exhibits a comparable pattern. Performance improves as $d$ increases from $1$ to $4$, then declines at $d=8$ and $d=16$. A very small subspace restricts the parameter directions available to explain the observed corrections, while a larger subspace does not necessarily provide a more informative realizability signal. The results favor a compact set of shared directions, with $d=4$ providing the strongest performance across both benchmarks and backbones.

Finally, increasing the diagnostic set size from $4$ to $16$ consistently improves performance. This is consistent with broader query coverage supporting the estimation of shared corrections and their cross-query consistency. Expanding the set to $32$ yields no further improvement and produces a small decline in the plotted means. Thus, $|\mathcal P_t|=16$ provides sufficient diagnostic evidence in these experiments, while the additional queries offer diminishing returns. Together, these results support the selected configuration across both mathematical reasoning and code generation.

\subsection{Development-Time Computational Cost}

In Table~\ref{development}, we report the computational cost of training the evolution advantage predictor on MuSiQue. Training involves three rounds, each comprising 24 decision points with one paired rollout per point, where each pair consists of an Update and a Wait branch, yielding 144 individual branch rollouts for each backbone. Rollout generation accounts for most of the computational cost, while predictor training introduces minimal additional overhead. Although rollout costs increase with backbone size, these expenses are incurred only during development and do not contribute to online inference or evolution costs.

\begin{table}[ht]
\centering
\caption{Development-time computational cost of advantage predictor training on MuSiQue.}
\renewcommand\arraystretch{1.1}
\resizebox{0.9\textwidth}{!}{
\begin{tabular}{c|ccc} 
\toprule[1.2pt]

\makecell{\centering\textbf{Backbones}} & Branch Rollouts (\#) & Rollout Cost (GPU-h) $\downarrow$ & Predictor Training (GPU-h) $\downarrow$   \\   \cmidrule[0.5pt](l{1pt}r{0pt}){1-4}

\textit{LLaMA-3.1-8B} & 144 & 15.3 & 0.5  \\

\textit{Qwen3.8-27B} & 144 & 42.8 & 0.7  \\

\bottomrule[1.2pt]
\end{tabular}}

\label{development}
\end{table}

\subsection{Multi-Seed Performance}

We evaluate all methods over three independent random seeds on four representative benchmarks, as shown in Table~\ref{multi_seed}. \textsc{Latch} consistently achieves the highest mean performance across all tasks, outperforming both conventional update strategies and stronger adaptive baselines. Moreover, \textsc{Latch} exhibits relatively low standard deviations across different task types, indicating stable performance under varying random seeds. These results further demonstrate the effectiveness and robustness of selective evolution across diverse reasoning tasks.

\begin{table*}[ht]
\centering
\caption{Multi-seed performance comparison on representative benchmarks under LLaMA-3.1-8B.}
\renewcommand\arraystretch{1.0}
\resizebox{0.77\textwidth}{!}{
\begin{tabular}{c|c|c|c|cc}
\toprule[1.2pt]
\multirow{2}{*}{\multirowcell{1.5}{\centering\textbf{Methods}}} & \multicolumn{1}{c|}{\centering\textbf{GSM8K}} & \multicolumn{1}{c|}{\centering\textbf{HumanEval+}} & \multicolumn{1}{c|}{\centering\textbf{BBH}} & \multicolumn{2}{c}{\centering\textbf{HotpotQA}} \\ \cmidrule[0.5pt](l{1pt}r{0pt}){2-6}

& EM $\uparrow$ & Pass@1 $\uparrow$ & Acc(\%) $\uparrow$ & EM $\uparrow$ & F1 $\uparrow$  \\ \cmidrule[0.8pt](l{1pt}r{0pt}){1-6}

\textsc{Vanilla}  & 77.6 $\pm \scriptstyle{0.8}$ & 60.5 $\pm \scriptstyle{1.9}$ & 57.8 $\pm \scriptstyle{1.1}$ & 34.9 $\pm \scriptstyle{1.3}$ & 44.1 $\pm \scriptstyle{1.0}$ \\

\textsc{Periodic} & 79.4 $\pm \scriptstyle{1.3}$ & 59.6 $\pm \scriptstyle{2.4}$ & 59.9 $\pm \scriptstyle{1.5}$ & 34.4 $\pm \scriptstyle{1.8}$ & 43.5 $\pm \scriptstyle{1.6}$ \\

\textsc{Always} & 81.8 $\pm \scriptstyle{1.4}$ & 65.2 $\pm \scriptstyle{2.0}$ & 62.5 $\pm \scriptstyle{1.5}$ & 38.9 $\pm \scriptstyle{1.7}$ & 48.1 $\pm \scriptstyle{1.8}$ \\

\textsc{Random}   & 77.8 $\pm \scriptstyle{1.6}$ & 60.3 $\pm \scriptstyle{2.7}$ & 57.7 $\pm \scriptstyle{1.8}$ & 36.5 $\pm \scriptstyle{2.2}$ & 44.7 $\pm \scriptstyle{1.9}$ \\

\textsc{Early}    & 79.8 $\pm \scriptstyle{1.1}$ & 60.1 $\pm \scriptstyle{1.6}$ & 59.8 $\pm \scriptstyle{1.2}$ & 35.0 $\pm \scriptstyle{1.7}$ & 45.5 $\pm \scriptstyle{1.3}$ \\

\textsc{ACE}      & 79.6 $\pm \scriptstyle{1.4}$ & 61.2 $\pm \scriptstyle{2.1}$ & 59.5 $\pm \scriptstyle{1.7}$ & 39.9 $\pm \scriptstyle{1.5}$ & 47.6 $\pm \scriptstyle{1.4}$ \\

\textsc{ReMe}     & 80.2 $\pm \scriptstyle{1.0}$ & 60.1 $\pm \scriptstyle{1.8}$ & 61.6 $\pm \scriptstyle{1.3}$ & 39.5 $\pm \scriptstyle{2.0}$ & 49.8 $\pm \scriptstyle{1.7}$ \\

\textsc{MaTTS}    & 82.9 $\pm \scriptstyle{1.5}$ & 66.1 $\pm \scriptstyle{2.5}$ & 64.3 $\pm \scriptstyle{1.6}$ & 38.3 $\pm \scriptstyle{2.3}$ & 49.1 $\pm \scriptstyle{2.0}$ \\

\textsc{EvolveR}  & 82.3 $\pm \scriptstyle{1.7}$ & 61.9 $\pm \scriptstyle{2.2}$ & 63.5 $\pm \scriptstyle{1.9}$ & 42.6 $\pm \scriptstyle{1.6}$ & 50.2 $\pm \scriptstyle{1.8}$ \\ \midrule[0.8pt]

\textsc{Latch} & \textbf{87.6} $\pm \scriptstyle{0.7}$ & \textbf{70.3} $\pm \scriptstyle{1.1}$ & \textbf{68.5} $\pm \scriptstyle{0.9}$ & \textbf{43.6} $\pm \scriptstyle{1.3}$ & \textbf{53.5} $\pm \scriptstyle{1.1}$ \\

\bottomrule[1.2pt]
\end{tabular}}
\label{multi_seed}
\end{table*}

\subsection{Spearman rank correlations}

We investigate the relationships between latent correction magnitude ($D$), local realizability ($R$), cross-query consistency ($C$), and measured Update–Wait Advantage ($A_{t,H}$), as shown in Table~\ref{spearman}. At each evolution decision point $t$, we compute $D_t=\frac{1}{|\mathcal{P}_t|}\sum_{i\in\mathcal{P}_t}\|\delta_i\|_2$, where $\delta_i$ denotes the deep-to-shallow correction defined in Eq.~(\ref{delta}), while $R_t$ and $C_t$ are defined by the realizability and consistency improvements in Eq.~(\ref{eq:predicted-evolution-advantage}). The measured advantage $A_{t,H}$ is obtained from paired Update–Wait rollouts in Eq.~(\ref{eq:evolution-advantage}), and Spearman rank correlations are computed across decision points on four representative benchmarks and two backbones. The results show that correction magnitude exhibits relatively weak correlations with evolution advantage, indicating that larger reasoning discrepancies alone do not reliably identify beneficial updates. In contrast, local realizability and cross-query consistency exhibit substantially stronger positive correlations across all evaluated settings, suggesting that jointly realizable and consistent corrections provide more informative evidence of potential evolution benefits than correction magnitude alone.

\begin{table*}[ht]
\centering
\caption{Spearman rank correlations between diagnostic signals and measured Update–Wait Advantage across representative benchmarks and backbones.}
\renewcommand\arraystretch{1.0}
\resizebox{0.78\textwidth}{!}{
\begin{tabular}{ccccccc} 
\toprule[1.2pt]
\multirow{2.7}{*}{\textbf{Benchmarks}} & \multicolumn{3}{c}{\textit{LLaMA-3.1-8B}} & \multicolumn{3}{c}{\textit{Qwen3.8-27B}} \\
\cmidrule(lr){2-4} \cmidrule[0.5pt](lr){5-7}
& $\rho(D,A)$ & $\rho(R,A)$ & $\rho(C,A)$ & $\rho(D,A)$ & $\rho(R,A)$ & $\rho(C,A)$  \\ \midrule[0.8pt]

\textbf{GSM8K} & 0.294 & 0.756 & 0.819 & 0.271 & 0.782 & 0.798  \\ 

\textbf{HumanEval+} & 0.339 & 0.724 & 0.775 & 0.318 & 0.748 & 0.762  \\

\textbf{BBH} & 0.351 & 0.737 & 0.791 & 0.319 & 0.763 & 0.774  \\

\textbf{HotpotQA} & 0.258 & 0.692 & 0.728 & 0.246 & 0.704 & 0.716 \\
    
\bottomrule[1.2pt]
\end{tabular}}
\label{spearman}
\end{table*}

\begin{table*}[ht]
\centering
\caption{Predictor Features Comparison under LLaMA-3.1-8B across different tasks.}
\renewcommand\arraystretch{1.0}
\resizebox{0.72\textwidth}{!}{
\begin{tabular}{c|c|c|c|c}
\toprule[1.2pt]
\multirow{2}{*}{\multirowcell{1.5}{\centering\textbf{Predictor Features}}} & \multicolumn{1}{c|}{\centering\textbf{GSM8K}} & \multicolumn{1}{c|}{\centering\textbf{HumanEval+}} & \multicolumn{1}{c|}{\centering\textbf{BBH}} & \multicolumn{1}{c}{\centering\textbf{HotpotQA}} \\ \cmidrule[0.5pt](l{1pt}r{0pt}){2-5}

& EM $\uparrow$ & Pass@1 $\uparrow$ & Acc(\%) $\uparrow$ & F1 $\uparrow$  \\ \cmidrule[0.8pt](l{1pt}r{0pt}){1-5}

\textsc{Accuracy}  & 81.5 & 62.8 & 61.2 & 46.5  \\

\textsc{Loss} & 82.3 & 64.2 & 62.6 & 46.3  \\

\textsc{Uncertainty} & 82.7 & 63.4 & 63.8 & 48.2  \\

\textsc{Gradient}  & 83.9 & 63.7 & 63.1 & 47.7  \\ \midrule[0.8pt]

\textsc{Latch} & \textbf{88.2} & \textbf{69.4} & \textbf{67.9} & \textbf{52.8}  \\ 

\bottomrule[1.2pt]
\end{tabular}}
\label{feature}
\end{table*}

\subsection{Predictor Features Comparison}

To evaluate the effectiveness of LATCH's diagnostic mechanism, we compare four alternative evolution advantage predictors based on simple features: \textsc{Accuracy}, \textsc{Loss}, \textsc{Uncertainty}, and \textsc{Gradient}, as shown in Table~\ref{feature}. \textsc{Accuracy} measures the mean verifier outcome, \textsc{Loss} the mean token-level negative log-likelihood of recorded completions, \textsc{Uncertainty} the mean predictive entropy across generated tokens, and \textsc{Gradient} the mean $\ell_2$ norm of adapter gradients. All features are computed from the same recent experience window, with \textsc{Loss}, \textsc{Uncertainty}, and \textsc{Gradient} evaluated under the current adapter. For a controlled comparison, all methods share the same training data, paired Update–Wait Advantage targets, predictor architecture, update budget, and OPSD settings, differing only in their input features. \textsc{Latch} consistently outperforms all simple-feature predictors across the evaluated benchmarks, although the strongest individual feature varies across tasks. These results suggest that conventional performance-, uncertainty-, and gradient-based signals alone provide limited evidence of the benefits of immediate evolution. By jointly modeling deep-to-shallow corrections, shared parameter realizability, and cross-query consistency, \textsc{Latch} provides more informative evidence for selecting beneficial updates, supporting the effectiveness of its diagnostic mechanism.

\end{document}